\documentclass[11pt]{article}

\usepackage[a4paper,margin=0.9in]{geometry}
\usepackage[round]{natbib}

\usepackage{amsthm}
\usepackage[colorlinks=true,
            linkcolor={blue!30!black},
            citecolor={blue!30!black},
            urlcolor={blue!30!black}]{hyperref}
\usepackage{amsmath,amssymb}
\usepackage{subcaption} % replaced subfigure with subcaption
\usepackage{xcolor}
\usepackage{array}
\usepackage{verbatim}
\usepackage{tabularx}
\usepackage{booktabs}
\usepackage{amsmath}
\usepackage{mathtools}
\usepackage{setspace}
\usepackage{esint}
\usepackage{booktabs}
 
\makeatletter
\usepackage{mathabx}
\usepackage{url}
\usepackage{float}
\usepackage{subcaption}
\usepackage{enumerate}
\usepackage{tikz, pgfplots}
\usetikzlibrary{matrix}
\usepackage{listings}

\newtheorem{theorem}{Theorem}
\newtheorem{lemma}{Lemma}
\newtheorem{proposition}{Proposition}

\newtheorem{assumption}{Assumption}

\newtheorem{remark}{Remark}

\newtheorem{contaminationinner}{Contamination Model}

\newenvironment{contamination}
  {\begin{contaminationinner}}
  {\end{contaminationinner}}

\newtheorem{shiftinner}{Distribution Shift}

\newenvironment{shift}
  {\begin{shiftinner}}
  {\end{shiftinner}}
  
  \newenvironment{talign*}
 {\let\displaystyle\textstyle\csname align*\endcsname}
 {\endalign}
\newenvironment{talign}
{\let\displaystyle\textstyle\align}
{\endalign}

\definecolor{traincolor}{HTML}{0B4FB3} 
\definecolor{traincontcolor}{HTML}{C51B1B}      % Case 1 (purple)
\definecolor{testcolor}{HTML}{1B7F2A}
\definecolor{excess}{HTML}{1F77B4}
\definecolor{theorem}{HTML}{D62728}
\definecolor{limit}{HTML}{E377C2}
\definecolor{grey}{HTML}{666666}
\newcommand{\legendbox}[1]{%
  \textcolor{#1}{\rule{0.55em}{0.55em}}%
}

\usepackage{babel}

\newcommand{\bP}{\mathbb{P}}

\newcommand{\cP}{\mathcal{P}}
\newcommand{\cQ}{\mathcal{Q}}

\newcommand{\cA}{\mathcal{A}}
\newcommand{\cB}{\mathcal{B}}

\newcommand{\cS}{\mathcal{S}}
\newcommand{\cX}{\mathcal{X}}
\newcommand{\cH}{\mathcal{H}}
\newcommand{\cR}{\mathcal{R}}
\newcommand{\cO}{\mathcal{O}}

\newcommand{\bR}{\mathbb{R}}

\newcommand{\bE}{\mathbb{E}}

\newcommand{\cF}{\mathcal{F}}

\newcommand{\cZ}{\mathcal{Z}}
\newcommand{\cY}{\mathcal{Y}}

\newcommand{\MMD}{\text{MMD}}

\newcommand{\TV}{\text{TV}}
\newcommand{\KL}{\text{KL}}

\newcommand{\simiid}{\overset{\text{iid}}{\sim}}
\usepackage{mathrsfs}
\newcommand{\test}{P^{\text{test}}}
\newcommand{\train}{P^{\text{train}}}
\newcommand{\traincont}{\tilde{P}^{\text{train}}}
\newcommand{\traincontn}{\tilde{P}^{\text{train}}_n}
\newcommand{\trainn}{P_n^{\text{train}}}
\newcommand{\testp}{p^{\text{test}}}
\newcommand{\trainp}{p^{\text{train}}}
\newcommand{\testxi}{P_{\Xi}^{\text{test}}}
\newcommand{\trainxi}{P_{\Xi}^{\text{train}}}
\newcommand{\testyxi}{\test_{Y|\Xi=\xi}}
\newcommand{\trainyxi}{\train_{Y|\Xi=\xi}}
\title{MMD-DRO Bridges Distributional and Contamination Robustness}

\author{%
Charita Dellaporta$^{1,}$\quad
Alessandro Barp$^{1,}$\quad
Fran\c{c}ois-Xavier Briol$^{1}$\\\vspace{0.6ex}
\small $^{1}$Department of Statistical Science, University College London, UK\\\vspace{0.4ex}
\small Corresponding author: \texttt{h.dellaporta@ucl.ac.uk}
}

\date{}
\begin{document}

\maketitle

% Optional: reset footnote style/numbering for the main text
% \renewcommand{\thefootnote}{\arabic{footnote}}
% \setcounter{footnote}{0}

\begin{abstract}
    Distributionally Robust Optimisation (DRO) mitigates train-test distribution shift, but can be highly sensitive to corrupted training data. Existing approaches to mitigate this issue require tailoring DRO to a particular pair of contamination model and distribution shift, and often offer little guidance on radius selection.
    We revisit Maximum Mean Discrepancy (MMD) DRO and show that a single formulation suffices to provide simultaneous robustness across a wide range of contamination models and distribution shifts, provided its radius is inflated by an explicit setting-dependent constant. 
    Our main result is an excess-risk bound covering Huber and adversarial contamination together with discrepancy-based, covariate and density-band shifts. 
    We further show via a minimax lower bound that the worst-case dependence on sample size, contamination level and MMD shift magnitude cannot be improved in general.
\end{abstract}

\section{Introduction}
Consider a scenario where a model is used to predict patient risk from routinely collected hospital measurements. The model will be used to make decisions about future patients, whose measurements follow some population distribution $\test$. The available data are last year's records, drawn from the population $\train$. 
The standard approach, which assumes $\test = \train$, is empirical risk minimisation (ERM), which underpins much of statistical learning \citep[see][]{shalev2014understanding}. Given independent and identically distributed (iid) training data $x_{1:n}\simiid \train$ in sample space $\cX$ and a loss function $f: \mathcal{Z} \times \mathcal{X} \rightarrow \mathbb{R}$, 
ERM seeks a decision or model parameters $z \in \cZ$ 
that minimise the empirical risk $\frac{1}{n}\sum_{i=1}^n f(z,x_i)$. 
This approach implicitly assumes that $\train=\test$, so that the empirical risk approximates the \textit{true risk} $\cR(z; \test) := \bE_{X \sim \test}[f(z, X)]$.
In practice, however, this assumption may fail due to limited training samples or distribution shift between $\train$ and $\test$, leading to suboptimal decisions at test time.

\begin{figure}[t]
\centering
\includegraphics[height=4.5cm]{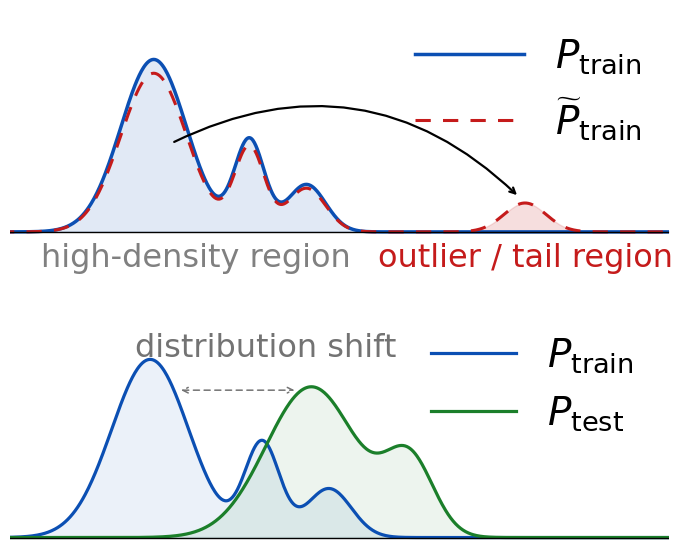}%
\hspace{1.5em}%
\includegraphics[height=4.5cm]{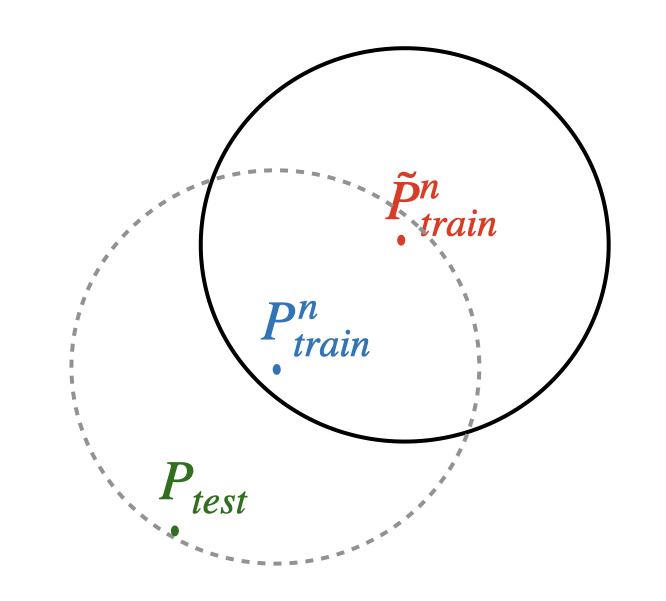}
\caption{\textit{DRO under corrupted train data and train-test distribution shift}. (\textit{Left}) The corrupted train distribution ($\traincont$, \legendbox{traincontcolor}) deviates from the clean train distribution ($\train$, \legendbox{traincolor}) due to contamination, illustrated by outliers in the tail region, while the test distribution ($\test$, \legendbox{testcolor}) is additionally shifted relative to the \textit{clean} $\train$. (\textit{Right}) An ambiguity set centred at $\traincontn$ can differ substantially from one centred at $\trainn$, potentially excluding $\test$. }
\label{fig:sketch}
\end{figure}

To hedge against finite samples and distribution shift, data-driven Distributionally Robust Optimisation (DRO) methodologies \citep[see e.g.][]{ben2013robust, mohajerin2018data} opt for a risk-averse approach by minimising the \textit{worst-case risk} over a set of distributions called the ambiguity set:
\begin{align} 
\label{eq:dro-general}
    \cR_{\scriptstyle\text{DRO}}(z; \rho, \trainn) : = \sup_{Q \in \cB_\rho(\trainn)} \bE_{X \sim Q} [f(z, X)].
\end{align}
This ambiguity set is usually defined as a ball of radius $\rho > 0$ around the empirical measure  $\trainn := \frac{1}{n} \sum_{i=1}^n \delta_{x_i}$, relative to some distance $D$ between distributions, i.e. $\cB_\rho(\trainn) := \{Q: D(\trainn, Q) \leq \rho\}$. 
By allowing for perturbations of $\trainn$, 
DRO seeks decisions that perform well on test distributions that are close but not exactly equal to the empirical distribution, 
yielding \textit{distributional robustness}. 
This is particularly relevant in machine learning applications like imaging \citep{fidon2020distributionally}, facial recognition \citep{cui2025learning} and fairness \citep{wang2020robust} where safeguarding against overfitting to training data and unseen data characteristics is crucial. 

However, this type of robustness can be insufficient if the training data itself is corrupted \citep{hashimoto2018fairness, zhai2021doro}. Returning to the hospital example, suppose a miscalibrated instrument on one ward reports noisy values, so that records are samples from a corrupted distribution $\traincont$. DRO then centres $\cB_\rho(\cdot)$ at the empirical measure of the observed, corrupted records $\traincontn$ rather than at $\trainn$. If $D$ is highly sensitive to extreme observations, the faulty ward displaces the centre of the ambiguity set substantially away from the underlying clean distribution, and the ambiguity set may miss $\test$ altogether, as illustrated in Figure \ref{fig:sketch}.

In the presence of corruptions, the objective is to make decisions that are \textit{simultaneously} insensitive to corrupted observations in the training data (i.e. contamination robustness) and robust to shifts between $\train$ and $\test$ (i.e. distributional robustness). Existing methods consider a variety of contamination models, including Huber contamination \citep{zhai2021doro, nietert2023outlier, bennouna2022holistic} and adversarial corruption \citep{li2025distributionally}, along with geometric or subpopulation shifts. However, they are typically tailored to a specific notion of contamination and distribution shift, making it difficult to extend them to other settings. Moreover, most of these approaches build on Wasserstein or $ \phi-$divergence-based ambiguity sets which, without modification, can be sensitive to corruptions in the observed data and, in the Wasserstein case, often lead to dimension-dependent statistical guarantees \citep{zeng2022generalization,nietert2023outlier,nietert2023robust}. Existing methods address this by tailoring the ambiguity set or the objective to the assumed contamination and shift. When these are correctly specified, a tailored method can be less conservative. However, our focus is instead on what can be guaranteed by a single, general formulation which can be suitable for many contamination and shift settings.

In this work, we argue that the choice of $D$ is the key ingredient to obtain contamination and distributional robustness across multiple settings.
Our contribution is theoretical in nature: we show that DRO approaches based on the Maximum Mean Discrepancy (MMD) \citep{staib2019distributionally, zhu2021kernel} provide a natural solution to the aforementioned challenges. 
The intuition behind this is that, with a bounded kernel, the contribution of each observation to the MMD is also bounded, so the effect of contamination on the MMD depends on the fraction of outliers rather than their magnitude. Consequently, extreme observations cannot dominate the ambiguity set in the same manner as under standard Wasserstein or $\phi$-divergence ambiguity sets. At the same time, appropriately choosing the ambiguity set radius $\rho$ allows MMD-DRO to safeguard against a broad range of train-test distribution shifts, preserving the distributional robustness of classical DRO.

Our main contribution is a unified treatment of contamination and distribution shift within MMD-DRO. Building on the arguments of \cite{zeng2022generalization}, Theorem \ref{thm:general} is a single excess-risk bound for MMD-DRO that holds simultaneously under Huber and adversarial contamination, and under discrepancy-based, covariate, and density-band shifts, including shifts measured in MMD, Wasserstein distance, total variation (TV) or Kullback-Leibler (KL) divergence. The bound consists of a decaying statistical term of dimension-free rate $\cO(n^{-1/2})$ and nonvanishing contamination and shift terms. 
We give an explicit radius sufficient to certify robustness in each setting (Table \ref{tab:radii}) drawing from results in the literature, and provide a novel minimax lower bound which establishes that the dependence on contamination level, MMD shift magnitude and sample size cannot be improved in general (Theorem \ref{thm:minimax}). The practical consequence is twofold: given a known contamination level and shift magnitude, Table \ref{tab:radii} gives the radius $\rho$ that certifies robustness. Conversely, a practitioner running MMD-DRO with a given $\rho$ can deduce which combinations of contamination and shift they are protected against with the guarantee of Theorem \ref{thm:general} unchanged.

\section{Background}
We denote by $\cX \subseteq \bR^{d_\cX}$ the data space and $\cZ \subseteq \mathbb{R}^{d_{\cZ}}$ the decision space. We further use $\cP(\cX)$ to denote the space of Borel probability measures on $\cX$. 

\subsection{DRO ambiguity set}

DRO methods typically aim to select the ambiguity set parameters $D$ and $\rho$
such that the worst-case risk in (\ref{eq:dro-general}) upper bounds the true risk: 
\begin{talign} \label{eq:true-risk-ub}
    \cR(z; \test) \leq \cR_{\text{DRO}}(z; \rho, \trainn), \quad \forall z \in \cZ.
\end{talign}
If (\ref{eq:true-risk-ub}) holds, then the DRO decision minimises an objective that is at least as large as the true risk. However, if the bound is too loose, the resulting decision may be overly conservative. 
Common choices include DRO with the Wasserstein distance \citep{gao2023distributionally, mohajerin2018data, Kuhn2019}, which aims to capture geometric distribution shifts, and DRO with $\phi$-divergences \citep{hu2013kullback, bayraksan2015data},
which primarily targets statistical uncertainty due to finite sampling. Although they both yield guarantees of the form in (\ref{eq:true-risk-ub}) and benefit from efficient optimisation methods, they can exhibit limitations in some settings. 
Most commonly used ambiguity sets based on $\phi$-divergences restrict their members to distributions with support inside the support of  $\trainn$, hence excluding $\test$ distributions with infinite or unseen support. 
%
% .
% 
%
Wasserstein-based DRO can avoid this problem, but to guarantee (\ref{eq:true-risk-ub}) either requires a choice of $\rho$ that scales like $n^{-1/\max\{d_\cX,2\}}$ and light-tail assumptions \citep[Theorem 3.5]{mohajerin2018data} or relies on conditions such as Lipschitzness and boundedness of the loss class \citep{gao2023finite, azizian2023exact, an2021generalization,leuniversal}. 

These limitations previously motivated the use of other discrepancy measures such as the MMD \citep{gretton2012kernel}. MMD-DRO 
applies to settings with infinite-dimensional decision spaces such as kernel ridge regression \citep{staib2019distributionally}, and admits strong dual formulations under assumptions on the loss $f(z,\cdot)$ or the data space $\cX$ without imposing assumptions on the data distributions \citep{zhu2021kernel}.
It further leads to excess-risk guarantees with dimension-free statistical rates and minimal dependence on $\cZ$ \citep{zeng2022generalization} for fixed kernel and bounded optimal-loss RKHS norm. 
These properties have led to several applications of MMD-DRO in areas including economics \citep{duan2024mmd}, dynamic programming \citep{romao2023distributionally} and posterior-informed DRO \citep{dellaporta2026decision}.

Our contribution is complementary to these established computational and statistical guarantees: we revisit MMD-DRO, and show it also provides robustness to a broad range of contamination settings in the training data and train-test distribution shifts. 
This perspective is consistent with a broader literature exploiting the robustness of MMD under bounded kernels, for example, in robust parameter estimation \citep{briol2019statistical, cherief2022finite}, generalisations of Bayesian inference \citep{cherief2020mmd, dellaporta2022robust, dellaporta2026robust, chen2025total, huang2023learning} and hypothesis testing \citep{schrab2025robust, fazeli2024semi}.
\vspace{-0.1cm}
\subsection{Maximum Mean Discrepancy in DRO} \label{sec:mmd-dro}
The MMD compares probability distributions through their kernel mean embeddings. Let $k: \cX \times \cX \rightarrow \bR$ be a positive-definite kernel with associated Reproducing Kernel Hilbert Space (RKHS) \citep{berlinet2011reproducing} $\cH_k$ and associated norm $\| \cdot \|_{k}$. For a distribution $P \in \cP_k(\cX) := \{P \in \cP(\cX): \int_{\cX} k(x, x) P(dx) < \infty\}$ its kernel mean embedding is $\mu_{P} := \bE_{x \sim P}[k(x,\cdot)]$ \citep[see][for a review]{muandet2017kernel}. The MMD between two distributions $P, Q \in \cP_k(\cX)$ is the distance between their embeddings, defined as
$
    \MMD_k(P, Q) := \|\mu_{P} - \mu_{Q} \|_{k},
$
and MMD-DRO minimises the objective in (\ref{eq:dro-general}) with the MMD-based ambiguity set defined as: 
\begin{align} \label{eq:mmd-as}
    \cB_{\rho,k}(\trainn) := \{Q \in \cP_k(\cX): \MMD_k(\trainn, Q) \leq \rho\}.
\end{align}
Under regularity conditions, \cite{zhu2021kernel} (Theorem 3.1) provide a strong dual formulation of the inner MMD-DRO supremum problem for compact spaces $\cX$, showing that minimising the objective in (\ref{eq:dro-general}) with ambiguity set $\cB_{\rho,k}(\trainn)$ over $z \in \cZ$ is equivalent to: 
\begin{equation} \label{eq:mmd-dro-dual}
    \begin{aligned}
        &\min_{z \in \cZ, g_0 \in \bR, g \in \cH_k} &&g_0 + \frac{1}{n}\sum_{i=1}^n g(x_i) + \rho \|g\|_{k} \\
        &\text{such that} &&f(z,x) \leq g_0 + g(x) \quad \forall x \in \cX.
    \end{aligned}
\end{equation}
This is a convex program when $f$ is convex in $z$, but an exact dual reformulation does not by itself imply computational tractability, since the constraint must hold for every $x \in \cX$.
In practice, (\ref{eq:mmd-dro-dual}) is approximated, either by discretising the constraint within semi-infinite programming (SIP) schemes \citep{vazquez2008generalized, zhu2021kernel}, or for larger-scale problems via stochastic functional gradient descent \citep{zhu2021kernel}.
Finite-constraint implementations, which we also use in Section \ref{sec:experiments}, however, do not certify feasibility over the continuous domain or provide a bound on the discretisation error, which may become costly in higher dimensions.
In this work, we focus on the statistical guarantees of the exact MMD-DRO minimiser.

\subsection{Contamination \& Distribution shifts}
The Huber contamination model \citep{huber1992robust} is the predominant model of outlier-robust DRO \citep{zhai2021doro,nietert2023outlier,bennouna2022holistic}, and is defined as follows: 
\begin{contamination}[Huber]\label{cont:huber}
    Given $\epsilon \in [0,0.5]$ and arbitrary contamination distribution $F \in \cP(\cX)$, $\traincont = (1-\epsilon) \train + \epsilon F$.
\end{contamination}
More recently, \cite{li2025distributionally} also focused on a stronger notion of contamination: adversarial outliers (also called the strong contamination model). 
\begin{contamination}[Adversarial] \label{cont:adv}
    Given $\epsilon \in [0,0.5]$, an adversary observes $x_{1:n} \simiid \train$ and replaces up to an $\epsilon-$fraction of the samples (at most $\lfloor \epsilon n \rfloor$) with arbitrary points, yielding $\traincontn$. 
\end{contamination}

These contamination models are typically combined with specific notions of train-test distribution shift. 
A common choice is train-test shifts defined by the discrepancy used to define the ambiguity set itself.
For instance, methods relying on the Wasserstein distance $W_p$ for some $p \geq 1$, (see Appendix \ref{app:wasserstein} for a formal definition) \citep{nietert2023outlier, wang2024outlier, li2025distributionally}, treat outliers in the presence of the geometric shift defined through $W_p(\train, \test) \leq \rho$. Similarly, \cite{zhai2021doro} consider $\phi-$divergences and are hence restricted only to subpopulation shifts where the test population is a subset of the training one. 
However, several other distribution shift settings are of interest to the DRO community, but existing approaches lack guarantees for them. 

\section{Theoretical guarantees} \label{sec:theory}
We now study MMD-DRO under the corrupted empirical measure $\traincontn$, under both \ref{cont:huber} and \ref{cont:adv}, using the ambiguity set $\cB_{\rho,k}(\traincontn)$ defined as in (\ref{eq:mmd-as}).
\subsection{Excess risk criterion}\label{sec:excess-risk}
DRO decisions are typically evaluated via excess risk criteria \citep[see e.g.][]{duchi2019variance, zeng2022generalization, iyengar2023hedging}. First, define the optimal and DRO minimisers as:
\begin{talign*}
    z^\star &\in \arg\min_{z \in \cZ} \cR(z; \test) \\
    z^{n,\rho} &\in \arg\min_{z \in \cZ} \cR_{\text{DRO}}(z; \rho, \traincontn).
\end{talign*}
\vspace{-0.1cm}
The excess risk associated with the decision $z^{n,\rho}$ is the additional risk, under $\test$, incurred by choosing $z^{n,\rho}$ instead of the optimal decision $z^\star$ and is given by $
    \cR(z^{n,\rho}; \test) - \cR(z^\star; \test)$.
Upper bounds on the excess risk are particularly informative as they capture dependence on the data and decision dimensionality ($d_\cX$ and $d_\cZ$ respectively), as well as the observed sample size $n$.
Notably, \cite{zeng2022generalization} studied these bounds for the MMD, Wasserstein and $\chi^2-$divergence yielding results that have minimal dependence on $\cZ$. 
We revisit the result for MMD-DRO and start with two main assumptions.
\begin{assumption} \label{as:kernel}
    There exists a constant $K < \infty$ such that $\sup_{x,x^\prime} k(x,x^\prime) \leq K$.
\end{assumption}
\begin{assumption} \label{as:rkhs}
    $f(z^\star,\cdot) \in \cH_k$.
\end{assumption}
Under these assumptions, MMD-DRO admits the following excess-risk bound in the absence of contamination or distribution shift.
\begin{theorem} \label{thm:zeng-mmd}[\cite{zeng2022generalization}, Theorem 4.1]
    Let $\test = \train = \traincont$ and  assume Assumptions \ref{as:kernel} and \ref{as:rkhs} hold. Then for $\rho = \rho_n := \sqrt{\frac{K}{n}} (1 + \sqrt{2 \log{(1/\delta)}})$ we have that with probability at least $1-\delta$:
        \begin{talign*}
            &\cR(z^{n,\rho_n}; \test) - \cR(z^\star; \test) 
        \leq 2 \| f(z^\star, \cdot) \|_{k} \rho_n.
        \end{talign*}
\end{theorem}
Assumption \ref{as:kernel} restricts the kernel to be bounded, a property that 
ensures all distributions admit a finite kernel mean embedding, i.e. $P \in \cP_k(\cX), \forall P \in \cP(\cX)$. It is satisfied by most commonly used kernels, such as the Gaussian/Radial Basis Function (RBF), exponential and Matérn kernels, and is therefore mild as a condition on the kernel alone.
However, jointly with Assumption \ref{as:rkhs}, it imposes a restriction on the optimal loss: by the reproducing property and the Cauchy-Schwarz inequality, $\sup_{x \in \cX}|f(z^\star,x)| \leq \sqrt{K}\|f(z^\star,\cdot)\|_k$, so Theorem \ref{thm:zeng-mmd}, as well as our results in the next sections, do not cover losses that are unbounded at $z^\star$. The assumption holds, for example, for losses given by finite kernel expansions (Section \ref{sec:expA}) and for the squared regression loss on bounded domains with a product Matérn kernel (Section \ref{sec:expB} and Appendix \ref{app:sec:expB}), and conditions of this type are common in the MMD-DRO literature \citep{zeng2022generalization}. Despite this restriction, Assumption \ref{as:rkhs} is, however, required only for the excess-risk analysis and not for solving the MMD-DRO problem itself, whose dual formulation in (\ref{eq:mmd-dro-dual}) holds without it. 

Notably, the resulting bound of Theorem \ref{thm:zeng-mmd} is of order $\cO(n^{-1/2})$, a rate independent of the data dimension $d_{\mathcal{X}}$.
Theorem \ref{thm:zeng-mmd} has been extended to the distribution shift case defined through the MMD only, i.e. $\MMD_k(\train,\test) \leq \rho_0$ for $\rho_0 \geq 0$ \citep[][Theorem E.2]{zeng2022generalization}. However, no explicit expressions for $\rho_0$ are provided to guarantee distributional robustness under different distribution shift settings. 
\subsection{Excess risk guarantee for MMD-DRO}
We now derive new excess risk results for MMD-DRO under training data contamination (under \ref{cont:huber} or \ref{cont:adv}) in addition to train-test distribution shift. 
We first state the general theorem and then specialise to different distribution shift settings.
These results rely on appropriately choosing the radius $\rho$: the bounded influence of the MMD with respect to extreme observations and distributional shifts allows us to guarantee that $\test \in \cB_{\rho, k}(\traincontn)$ with high probability for a specific choice of $\rho$.

\begin{theorem}
\label{thm:general}
    Suppose Assumptions \ref{as:kernel} and \ref{as:rkhs} hold
    and that there exist constants $\rho_{C}, \rho_{S} \geq 0$, independent of $n,\delta$ and dependent on the contamination and distribution shift setting respectively, such that 
    $\MMD_k(\train,\traincont) \leq \rho_C$ or $\MMD_k(\trainn,\traincontn) \leq \rho_C$, and $\MMD_k(\train,\test) \leq \rho_S$. Then
    for all $n$ and $\delta \in (0,1)$, choosing $\rho := \rho(\delta,n)$ where
\begin{talign*}
    \rho(\delta,n) := \rho_{C} + \rho_{S} + \sqrt{\frac{K}{n}}\left(1+\sqrt{2 \log(1/\delta)} \right)
\end{talign*}
    yields, with probability at least $1-\delta$, $\test \in \cB_{\rho, k}(\traincontn)$ and consequently
    \begin{talign*}
        \cR(z^{n,\rho}; \test) - \cR(z^\star; \test) \leq 2 \rho(\delta,n) \| f(z^\star, \cdot) \|_{k}.
    \end{talign*}
\end{theorem}
The proof is provided in Appendix \ref{app:proof-thm-gen} and the result holds under the same assumptions as Theorem \ref{thm:zeng-mmd}.
It follows a standard structure: Lemma \ref{lem:mmd-conc} (adapted from \citealt{briol2019statistical}) controls the sampling error, the triangle inequality in $\cH_k$ yields the containment $\test \in \cB_{\rho,k}(\traincontn)$, and the excess-risk step follows \citet[Theorem 4.1]{zeng2022generalization} with the inflated radius. 
Importantly, in Section \ref{sec:special-cases}, we identify explicit forms of $\rho_C$ and $\rho_S$ under which the result applies simultaneously across contamination and shift settings.
Theorem \ref{thm:general} shows that the excess-risk guarantee consists of a term
$2(\rho_C+\rho_S)\|f(z^\star,\cdot)\|_{k}$ that does not vanish with the sample size, and a statistical
term of order $n^{-1/2}$ at fixed confidence. For fixed $\rho_C$ and $\rho_S$, the statistical
term vanishes while the upper bound retains a nonzero contribution whenever $\rho_C+\rho_S>0$ and $\|f(z^\star,\cdot)\|_{k}>0$.
We further quantify in Section \ref{sec:expA} when the bound is informative.
In the absence of contamination, distribution shift or both, we have $\rho_C = 0$ and/or $\rho_S = 0$, yielding standard data-driven DRO. This limiting behaviour differs from that of some existing methods: for example, when $\rho_S = 0$, the OR-WDRO method of \cite{nietert2023outlier} behaves like a TV/CVaR worst-case objective, which can be sensitive to outliers \citep[see][Lemma 3.3 for a discussion]{li2025distributionally}.

These results do not constrain $\train$ or $\test$ in any way beyond the distribution-shift setting considered: the assumptions concern the kernel and the loss at the test-optimal decision. 
Assumptions also enter MMD-DRO through the dual formulation of (\ref{eq:mmd-dro-dual}), but they restrict the loss and the data space rather than the data distributions, and are therefore verifiable by the decision-maker.
Overall, existing works offer different trade-offs: some do not provide finite-sample excess risk guarantees, while others rely on additional assumptions about the data distributions.
For instance, the OR-WDRO method of \cite{nietert2023outlier} requires both smoothness assumptions on $f(z^\star,\cdot)$ and additional restrictions on the distributions considered in the ambiguity set (and hence $\train$ and $\test$) such as bounded covariance or sub-Gaussianity. Under these assumptions, guaranteeing that $\test$ lies in the ambiguity set requires a radius of order $n^{-1/d_\cX}$, which both sets the excess-risk rate and means the sample size needed for a given radius grows exponentially in $d_\cX$.
Moreover, the specified radius relies on constants that are not always available in closed form, and so cannot always be used in practice.
Conversely, OR-WDRO does not require $f(z^\star,\cdot)$ to lie in an RKHS and, since it is tailored to its contamination and shift model, it can be less conservative than MMD-DRO when that model is correctly specified (see Section \ref{sec:expB}).

Proposition \ref{prop:huber-adv} in the next subsection shows that $\rho_C=2\epsilon\sqrt K$ is admissible under both contamination models. Thus, at fixed confidence, the
upper bound depends on $\epsilon\sqrt K$, $\rho_S$, and $\sqrt{K/n}$. The following theorem shows that these dependencies are unavoidable in the worst case, up to a universal constant, with the shift contribution truncated at scale $\sqrt K$.
\begin{theorem}[Minimax lower bound] \label{thm:minimax}
Let $\cX = \bR^{d_{\cX}}$. For every $B,K>0$, there exist a decision space $\mathcal Z$, a bounded characteristic kernel satisfying
Assumption \ref{as:kernel}, and a nonnegative loss satisfying $\sup_{z\in\mathcal Z}\|f(z,\cdot)\|_{k}\le B$, such that, for every $n\ge1$, $\epsilon\in[0,0.5]$, and $\rho_S\ge0$, under either contamination model \ref{cont:huber} or \ref{cont:adv},
\begin{align*}
\inf_{\hat{z}:\cX^n \rightsquigarrow \cZ}&\sup_{\mathcal{I}}
\text{Pr}_{\mathcal{I}}\Bigg(
\cR(\hat{z}(\tilde{x}_{1:n});\test) - \cR(z^\star;\test)    \ge cB\left[
\epsilon\sqrt K+\min\{\rho_S,\sqrt K\}
+\sqrt{\frac Kn} \right]
\Bigg) \ge\frac18,
\end{align*}
where $c>0$ is a constant independent of $B,K,n,\epsilon,\rho_S$ and $\tilde{x}_{1:n}$ denotes the contaminated training sample under either \ref{cont:huber} or \ref{cont:adv}. 
Here the supremum is over admissible instances $\mathcal{I}$ which consist of triplets $\train, \test$ and $\traincont$ (under \ref{cont:huber}) or $\train$, $\test$ and a Borel measurable adversarial map $A : \cX^n \to \cX^n$ (under \ref{cont:adv}), satisfying $\MMD_k(\train,\test) \leq \rho_S$ and $\ref{cont:huber}$ or $\ref{cont:adv}$, whereas the infimum is over all measurable randomised decision rules $\hat{z}: \cX^n \rightsquigarrow \cZ$.
\end{theorem}
Thus, at any fixed confidence level greater than $7/8$, the dependence on sample size, contamination level, and MMD shift radius cannot be improved uniformly, up to universal constants and saturation of the shift magnitude. The formal minimax definitions and proof, which is largely based on Le Cam's method \citep[see][Lemma 15.9]{Wainwright_2019}, are  in Appendix \ref{app:minimax}. Similar arguments have been used to prove minimax optimal properties of MMD estimation \citep{tolstikhin2016minimax} and kernel discrepancies more generally \citep{cribeiro2026minimax}.
\begin{remark} \label{rem:erm-minimax}
    Theorem \ref{thm:minimax} shows that the rate of Theorem \ref{thm:general} cannot be improved in general, but on its own it does not establish an advantage of MMD-DRO over ERM. Indeed, under the uniform condition $\sup_{z \in \cZ}\|f(z,\cdot)\|_k \leq B$ of Theorem \ref{thm:minimax}, unregularised ERM on the contaminated sample, $\hat{z}_{\text{ERM}} \in \arg\min_{z \in \cZ} \cR(z;\traincontn)$, attains the same worst-case rate, since
\begin{talign*}
\cR(\hat{z}_{\text{ERM}};\test) - \cR(z^\star;\test) \leq 2\sup_{z \in \cZ}|\cR(z;\traincontn) - \cR(z;\test)| \leq 2B\,\MMD_k(\traincontn,\test),
\end{talign*}
and the last term is bounded by $2B\rho(\delta,n)$ with probability at least $1-\delta$ by the argument of Theorem \ref{thm:general}.
The distinction is that Theorem \ref{thm:general} only requires regularity of the test-optimal loss, $\|f(z^\star,\cdot)\|_k < \infty$, which can be much smaller than the uniform bound $B$. In Appendix \ref{app:erm-example}, we give an explicit example in which ERM selects a suboptimal decision with probability tending to one, whereas MMD-DRO with the radius of Theorem \ref{thm:general} selects the test-optimal decision on the same event.
\end{remark}
Finally, the prescribed radius of Theorem \ref{thm:general} is sufficient to ensure that the ambiguity set contains the test distribution with probability at least
$1-\delta$ but it need not be the smallest radius providing this coverage.
This is compatible with the worst-case lower bound of Theorem \ref{thm:minimax}, which establishes unavoidable dependence on $\epsilon, n, \rho_S$ in the worst-case. 
The difficulty, however, lies in obtaining non-trivial formulations of $\rho_C$ and $\rho_S$, relative to the specific distribution shift and contamination settings.

\subsection{Special cases of $\rho_C$ and $\rho_S$} 
\label{sec:special-cases}
We now provide formulations for $\rho_C$ and $\rho_S$ for some commonly studied settings and give a summary in Table \ref{tab:radii}. 
\subsubsection{Contamination settings} 
We first consider Huber (\ref{cont:huber}) and adversarial (\ref{cont:adv}) contamination, following existing contamination guarantees for MMD-based statistical estimators \citep{briol2019statistical,cherief2022finite}. 
\begin{proposition} \label{prop:huber-adv}
Suppose either \ref{cont:huber} or \ref{cont:adv} holds, and Assumption 1 holds. Then $\MMD_k(\train,\traincont) \leq \rho_C$ (under \ref{cont:huber}) and $\MMD_k(\trainn,\traincontn) \leq \rho_C$ (under \ref{cont:adv}) with $\rho_C= 2 \epsilon \sqrt{K}$. If additionally $k(x,x^\prime) \geq 0$ for all $x,x^\prime \in \cX$, then we can take $\rho_C = \epsilon \sqrt{2K}$.   
\end{proposition}
See Appendix \ref{app:proof-cont} for a proof.
These bounds hold uniformly over all contaminating distributions under \ref{cont:huber} and all admissible adversarial replacements under \ref{cont:adv}.
The key point is that replacing a single observation by an arbitrary outlier changes the empirical distribution by at most $2\sqrt{K}/n$ in MMD, so replacing an $\epsilon$-fraction of the sample changes it by at most $2\epsilon\sqrt{K}$. This depends on the fraction of outliers and not on their magnitude, so inflating the radius by $\rho_C$ suffices to cover the clean training distribution with high probability. By contrast, the Wasserstein distance on an unbounded domain can grow arbitrarily under a fixed fraction of increasingly distant outliers, so an analogous radius allowance based only on the contamination fraction is unavailable without further restrictions or changes to the DRO formulation. This compares properties of the discrepancies themselves rather than DRO approaches, as several of them modify the ambiguity set or objective precisely to achieve outlier robustness \citep{nietert2023outlier, bennouna2022holistic}.
In practice, $\epsilon$ is unknown. Instead, as is common in the robustness literature, the decision-maker specifies an upper bound $\bar\epsilon$ and uses $\rho_C = 2\bar\epsilon\sqrt{K}$ (or $\rho_C = \bar\epsilon\sqrt{2K}$ for pointwise nonnegative kernels). The guarantee of Theorem \ref{thm:general} then applies whenever $\epsilon \leq \bar\epsilon$. Alternatively, $\bar\epsilon$ can represent the contamination level against which the decision-maker wishes to protect.  
For example, under \ref{cont:huber}, pointwise nonnegative kernel and $\rho_S=0$, a user-selected radius $\rho^\prime$ guarantees (w.p. at least $1-\delta$) the conclusions of Theorem \ref{thm:general} whenever 
$$\epsilon \leq \frac{1}{\sqrt{2K}}\left(\rho^\prime - \sqrt{\frac{K}{n}}\left(1+\sqrt{2\log\left(\frac{1}{\delta}\right)}\right)\right).$$

\begin{table}[t]
\caption{Explicit choices of $\rho_S$ and $\rho_C$ satisfying the conditions of Theorem~\ref{thm:general} and \emph{additional} required assumptions.}
\label{tab:radii}
\centering
\begin{tabularx}{\textwidth}{@{}l >{\raggedright\arraybackslash}X l@{}}
\toprule
\textbf{Setting} & \textbf{Additional assumptions} & $\rho_C$ / $\rho_S$ \\
\midrule
\begin{tabular}[t]{@{}l@{}}\ref{cont:huber} (Huber) /\\ \ref{cont:adv} (Adversarial)\end{tabular}
  & $k(x,x') \geq 0$, $\forall x,x' \in \cX$
  & $\epsilon\sqrt{2K}$ \\
\ref{shift:geom} ($D_S=\MMD_k$)
  & --
  & $\rho_0$ \\
\ref{shift:geom} ($D_S=W_p$)
  & $k(x,x')=k_0(x-x')$; see Prop.~\ref{prop:geom}
  & $\rho_0\sqrt{\lambda_{\max}(-\nabla^2 k_0(0))}$ \\
\ref{shift:geom}/\ref{shift:cov} ($D_S=\TV$)
  & --
  & $2\sqrt{K}\rho_0$ \\
\ref{shift:geom}/\ref{shift:cov} ($D_S=\KL$)
  & --
  & $\sqrt{2K\rho_0}$ \\
\ref{shift:density-band} (Density band)
  & $\gamma_L,\gamma_U:\cX\to[0,\infty)$ measurable; $\gamma_0$ as in Prop.~\ref{prop:density-band}
  & $\gamma_0\sqrt{K}$ \\
\ref{shift:cov} ($D_S=\MMD_{k_\Xi^2}$)
  & Product kernel, bounded CME; see Prop.~\ref{prop:cov}
  & $\rho_0\,\|C_{Y\mid\Xi}\|_o$ \\
\ref{shift:cov} ($D_S=W_p$)
  & Product kernel, bounded CME, $k_\Xi(\xi,\xi')=k_0(\xi-\xi')$; see Prop.~\ref{prop:cov}
  & $\rho_0\|C_{Y\mid\Xi}\|_o\sqrt{2k_0(0)\,\lambda_{\max}(-\nabla^2 k_0(0))}$ \\
\bottomrule
\end{tabularx}
\end{table}
\subsubsection{Distribution shift settings} 
We first consider the most commonly studied distribution shift setting, which is based on a measure of distance between distributions.
\begin{shift}[Discrepancy-based shift] \label{shift:geom}
     Given a discrepancy $D_S: \cP(\cX) \times \cP(\cX) \rightarrow [0,\infty) $, suppose that $D_S(\train, \test) \leq \rho_0$ for some $\rho_0 \geq 0$.
\end{shift}
Most existing works define discrepancy-based shifts using the same distance measure as that used to construct the ambiguity set, i.e. $D=D_S$. 
In this work, we consider the case where $D_S =\text{MMD}_k$ and also show that our guarantees can extend to the geometric shift case ($D_S = W_p$) when $k$ is translation invariant, using existing results on controlling the Wasserstein distance with the MMD \citep{vayer2023controlling}, as well as the Total Variation ($D_S = \TV$) and KL divergence ($D_S = \KL$) cases.
\begin{proposition} \label{prop:geom}
Suppose \ref{shift:geom} and Assumption \ref{as:kernel} hold. Then 
\begin{itemize}
    \item for $D_S = \MMD_k$, we have
$\MMD_k(\train,\test) \leq \rho_0$,
\item for $D_S = \TV$ we have $\MMD_k(\train,\test) \leq 2 \sqrt{K} \rho_0$,
\item for $D_S = \KL$ we have $\MMD_k(\train,\test) \leq \sqrt{2K \rho_0}$.
\end{itemize}
Moreover, if $k$ is translation invariant, i.e. $\forall x,x^\prime \in \cX$, $k(x,x^\prime) = k_0(x-x^\prime)$ for some continuous, real-valued, positive definite function $k_0$ on $\bR^{d_\cX}$, which is twice differentiable at the origin,  then
\begin{itemize}
    \item for $D_S = W_p$ for some $p \geq 1$, with the Euclidean metric and $\train,\test \in \cQ_p(\cX)$ (see Appendix \ref{app:wasserstein}), we have
$\MMD_k(\train,\test) \leq \rho_S$  with $\rho_S= \rho_0 \sqrt{\lambda_{\text{max}}(-\nabla^2k_0(0))}$, 
\end{itemize}
where $\lambda_{\text{max}}(A)$ denotes the largest eigenvalue of matrix $A$.
\end{proposition}
See Appendix \ref{app:proof-geom} for a proof.
Examples of translation-invariant kernels include the widely used RBF and Matérn kernels. 
For example, for the RBF kernel, defined as $$k_\sigma(x,x^\prime) := \exp\left(-1/(2\sigma^2)\| x-x^\prime\|^2 \right)$$ for some $\sigma > 0$, the required constant simplifies to $\rho_S = \rho_0/\sigma$ (see Appendix \ref{app:rbf-constant}). 

Next, we study the setting of a density band model, in which the test distribution density lies within an error band of the train distribution density. This type of shift can capture shape disparities such as heavier tails or taller modes. 
     \begin{shift}[Density band model]\label{shift:density-band}        
     Suppose $\train$, $\test$ admit Lebesgue densities $\trainp$ and $\testp$ respectively. We consider the setting where $\testp$ lies within a band around $\trainp$, i.e. there exist measurable $\gamma_L, \gamma_U: \cX \to [0,\infty)$ such that $\trainp(x) - \gamma_L(x) \leq \testp(x) \leq \trainp(x) + \gamma_U(x)$ for a.e. $x \in \cX$. 
\end{shift}
Ambiguity sets based on density bands have been studied in contamination-free DRO \citep{chen2022distributionally,mevissen2013data, de2020distributionally} to incorporate information about the shape of $\testp$. However, these approaches rely on an accurate density estimate from the empirical data and on efficient algorithms for solving the resulting optimisation problem, both of which can be challenging in practice. Below, we show that MMD-DRO naturally controls density band shifts between $\trainp$ and $\testp$ under mild assumptions, by relying on similar arguments made in the robust hypothesis testing literature \citep{liu2025robustness}, extending them to the MMD. 

\begin{proposition} \label{prop:density-band}
    Suppose \ref{shift:density-band} and Assumption \ref{as:kernel} hold and define
    \begin{align*}
        \Gamma_L:=\int_{\cX}\gamma_L(x) dx, \quad \Gamma_U:=\int_{\cX}\gamma_U(x) dx, \quad \gamma_0:=\min \left\{\int_{\cX}\max\{\gamma_L(x),\gamma_U(x)\}dx,2\Gamma_L,2\Gamma_U \right\}.
    \end{align*}
Then $\MMD_k(\train, \test) \leq \rho_S$ with $\rho_S = \gamma_0 \sqrt{K}$.
\end{proposition}
See Appendix \ref{app:proof-band} for a proof.
Finally, we consider the setting of covariate shift, often studied in DRO to account for shifts in the underlying covariate distribution, for example, to make decisions that generalise well to populations of different characteristics \citep{wang2024contextual}.  

\begin{shift}[Covariate shift] \label{shift:cov}
    Consider the supervised learning setting where $X := (\Xi,Y) \in \cS \times \cY := \cX$ and 
    $\train(d\xi, dy) = \train_{Y | \Xi = \xi}(dy) \train_{\Xi}(d\xi)$
    where $\train_{\Xi} \in \cP(\cS)$ is the marginal covariate distribution and $\xi \mapsto \train_{Y|\Xi=\xi} \in \cP(\cY)$ is a Markov kernel.
    Given a discrepancy $D_S: \cP(\cS) \times \cP(\cS) \rightarrow [0,\infty) $, we consider a shift in the marginal covariate distribution while the conditional distribution remains the same, i.e. $D_S(\trainxi, \testxi) \leq \rho_0$ for some $\rho_0 \geq 0$, and $\trainyxi = \testyxi$ for $(\trainxi + \testxi)$-a.e.\ $\xi \in \cS$. 
\end{shift} 
Under \ref{shift:cov}, the TV and KL divergences between the joints equal those between the corresponding covariate marginals, hence, Proposition \ref{prop:geom} gives the same expressions for $\rho_S$ when $D_S=\TV$ or $D_S=\KL$ under \ref{shift:cov}.
For $\MMD_k$ and $W_p$, we need to impose additional assumptions on the conditional mean embedding (CME) operator \citep[see][]{alquier2024universal}.
Table~\ref{tab:radii} summarises the resulting expressions and the precise assumptions, statements and proofs are in Appendix \ref{app:sec:cov}.

Note that the constants in Table \ref{tab:radii} convert bounds on the contamination level and shift magnitude into radius allowances. To use the radius in Theorem \ref{thm:general}, the decision-maker must therefore upper-bound the quantities listed in Table \ref{tab:required-info} (Appendix \ref{app:required-info}).
These bounds can come from prior knowledge, domain constraints, or a specified robustness budget.
Conversely, for a chosen radius, Table \ref{tab:radii} identifies the combinations of contamination and shift budgets covered by the guarantee.

\begin{figure}[t]
    \centering    \includegraphics[width=\linewidth]{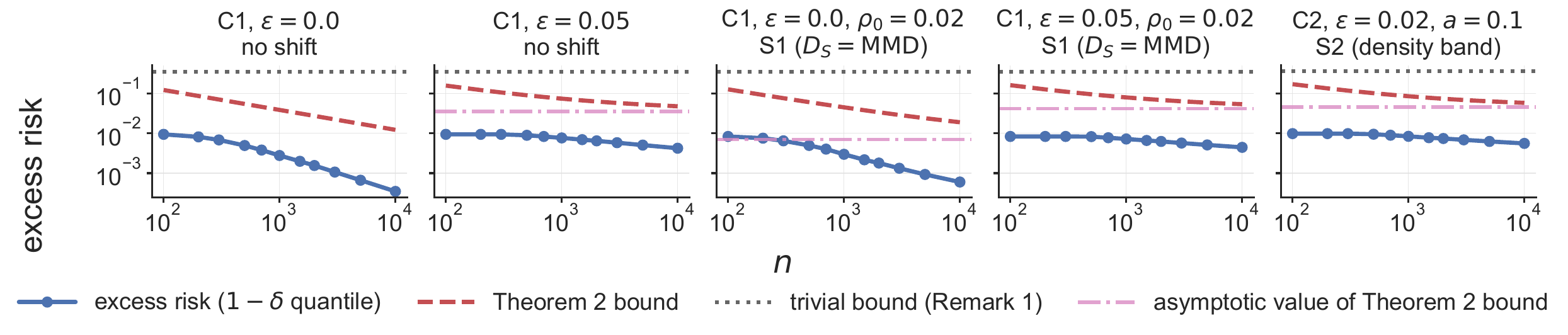}
    \caption{Empirical $0.95$-quantile of the MMD-DRO excess risk over $500$ replications against the theoretical bound $2\rho(\delta,n)\|f(z^{\star},\cdot)\|_{k}$ with $\delta=0.05$, the trivial bound $2\sqrt{K}\|f(z^{\star},\cdot)\|_{k}$, valid when $\test \in \cB_{\rho,k}(\traincontn)$ (Remark \ref{rem:nonvacuous}) and the asymptotic value of the theoretical bound $2(\rho_{C} + \rho_{S})\|f(z^{\star},\cdot)\|_{k}$. 
 }
    \label{fig:rate}
\end{figure}
\section{Experiments}
\label{sec:experiments}
Our experiments serve two purposes. First, we compare numerically evaluated discrepancies and empirical excess-risk quantiles with the theoretical bounds in a controlled synthetic problem (Section \ref{sec:expA}), and then we study the effect of radius inflation in regression (Section~\ref{sec:expB}).
Our focus is on evaluating the results of Section \ref{sec:theory} and the guarantees it provides under standard numerical procedures in the MMD-DRO literature, which are based on finite-constraint approximations of MMD-DRO \citep[][Section 4]{zhu2021kernel}. We use ERM as a reference to assess the effect of introducing distributional robustness.
Comparisons with outlier-robust DRO methods tailored to specific settings are not entirely straightforward because of an asymmetry in the information each method can use: Table \ref{tab:radii} converts a contamination budget together with an MMD, Wasserstein, TV, KL, density-band or covariate shift budget into an MMD radius, whereas tailored methods such as OR-WDRO \citep{nietert2023outlier} or holistic robust DRO \citep{bennouna2022holistic} require the shift budget to be given in their own geometry.
In Section \ref{sec:expB}, we therefore compare with OR-WDRO in a setting where both methods can be given the same information. Our experiments do not aim to establish superiority of MMD-DRO over tailored methods, but rather to illustrate the trade-off between generality and conservativeness.
Full experimental details are provided in Appendix \ref{app:exps}.
\subsection{Validation of the excess-risk bound} \label{sec:expA}
\begin{figure}[h!]
    \centering
    \includegraphics[width=0.6\linewidth]{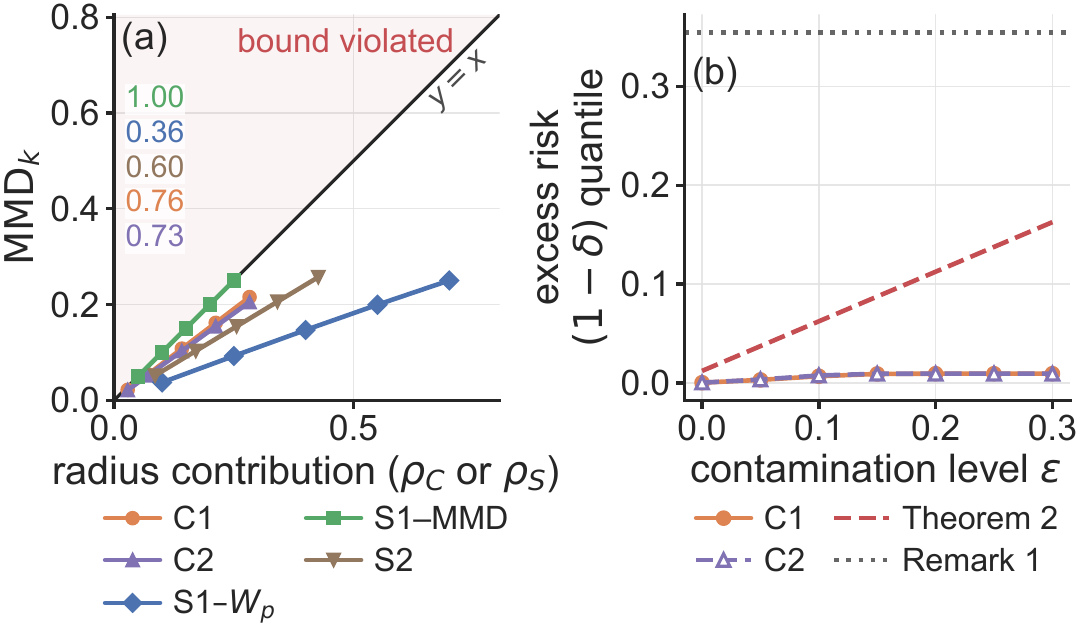}
    \caption{(a) Measured $\MMD_k$ against $\rho_C$ or $\rho_S$. Coloured annotations give the measured-to-bound ratio at the rightmost point of each curve. (b) Empirical $0.95$-quantile of the MMD-DRO excess risk over 500 replications. Red dashed denotes the bound of Theorem \ref{thm:general}, grey dotted denotes the trivial bound from Remark \ref{rem:nonvacuous}. }
    \label{fig:expA-tightness-cont}
\end{figure}

We study a synthetic problem for which the optimal decision, risk and RKHS norm have explicit expressions in terms of kernel moments that we can evaluate numerically.  
This allows us to evaluate the discrepancy bounds in Table \ref{tab:radii} and compare the empirical excess risks of the numerical decisions with the bound for the exact MMD-DRO minimiser.
We take $\cX = [-1,1]$, the RBF kernel $k_\sigma$ with $\sigma=0.2$ such that Assumption \ref{as:kernel} holds with $K=1$ and decision space $\cZ = \Delta^4 := \{z \geq 0: \sum_{j=1}^4 z_j = 1\}$. Let $f(z,x) = \sum_{j=1}^4 z_j^2 k_\sigma(u_j,x)$ for $u_{1:4} := (-0.75, -0.25, 0.25, 0.75)$. 
Since $f(z,x)$ is a finite kernel expansion, $f(z, \cdot) \in \mathcal{H}_k$ for all $z \in \Delta^4$ satisfying Assumption \ref{as:rkhs}. $\train$ is the equal-weight mixture of $\mathcal{N}(-0.4,0.15^2)$ and $\mathcal{N}(0.4,0.15^2)$, conditioned on $X\in[-0.85,0.85]$ and renormalised (see Appendix \ref{app:closed-forms} for details).
\paragraph{MMD control}Figure \ref{fig:expA-tightness-cont} (a) compares the contamination and shift MMD with the corresponding constants $\rho_C$ or $\rho_S$ from Table~\ref{tab:radii}, while increasing the magnitude parameter of each setting. 
We consider specific instances of each contamination and shift model. Under \ref{cont:huber}, observations are independently replaced with probability $\epsilon$ by draws from $\mathrm{U}[0.8,1]$. Under \ref{cont:adv}, we replace $\lfloor\epsilon n\rfloor$ uniformly selected observations by a numerical maximiser of $f(z^\star,x)$ over $\mathcal X$, giving a loss-targeted attack. For the shifts, we use translations under \ref{shift:geom}-$W_p$, mixtures with a Gaussian bump under \ref{shift:geom}-$\MMD_k$, and a multiplicative density perturbation under \ref{shift:density-band}.
Full constructions are given in Appendix~\ref{app:sec:A}.
Throughout this section, $\rho_C = \epsilon\sqrt{2K}$ and $\rho_S$ are computed from the true simulated contamination level and shift parameters, so the radius is oracle-based. 
All displayed discrepancies lie below their bounds, with equality for the MMD-calibrated shift by construction. The other settings exhibit varying conservativeness, with measured-to-bound ratios between $0.36$ and $1$ at the largest shift/contamination levels tested for the selected distributions and adversarial attacks.

\begin{remark}\label{rem:nonvacuous}
  Under Assumptions \ref{as:kernel} and \ref{as:rkhs}, $\MMD_k(P,Q) \leq 2\sqrt{K}$ for any $P,Q$, and Theorem \ref{thm:general} gives 
    $\cR(z^{n,\rho};\test)-\cR(z^\star;\test) \leq 2\|f(z^\star,\cdot)\|_k \min\{\rho,\sqrt{K}\}$ whenever $\test \in \cB_{\rho,k}(\traincontn)$. 
    Thus, the bound based on $\rho(\delta,n)$ improves on the trivial bound when $\rho(\delta,n) <\sqrt{K}$. For our RBF experiment, $K=1$ so the condition $\rho(\delta,n) < 1$ indicates when the radius-dependent guarantee makes the bound more informative.
\end{remark}
\paragraph{Excess risk} 
Figure \ref{fig:rate} compares empirical excess risk quantiles from 500 replications with the theoretical bounds. 
Throughout the tested range, the quantiles remain well below the Theorem $\ref{thm:general}$ bounds, which apply to the exact MMD-DRO minimisers and themselves improve on the trivial bound, holding under $\test \in \cB_{\rho,k}(\traincontn)$ (see Remark \ref{rem:nonvacuous}). Excess risk decreases faster in the clean and shift-only settings than in the contaminated settings, while in all cases the radius-dependent bounds remain below the trivial bound over the tested sample sizes.
At fixed $n=10^4$, increasing $\epsilon$ initially increases excess risk before a plateau is reached under both \ref{cont:huber} and \ref{cont:adv}, while the theoretical bound continues to increase linearly (Figure \ref{fig:expA-tightness-cont}b). 
This is likely because the MMD-DRO decision approaches the same minimax decision over $\cX$ and becomes insensitive to $\epsilon$.

\subsection{Radius inflation in regression} \label{sec:expB}
We examine the practical benefits and costs of radius inflation in linear regression. To avoid overly conservative decisions, we select the sampling part of the radius by cross-validation (CV), as is common in the DRO literature \citep{mohajerin2018data}, and investigate the effect of inflating this radius by $\rho_C$ and $\rho_S$ separately and jointly. This is an illustrative, oracle-based study: $\rho_C = \epsilon\sqrt{2K}$ uses the true simulated contamination fraction $\epsilon$ and $\rho_S$ is estimated from independent train and test samples. CV selects only the sampling radius $\widehat\rho_{\mathrm{CV}}$, which is then inflated by $\rho_C$, $\rho_S$ or both. 
In practice, $\epsilon$ and the shift magnitude would be replaced by user-specified budgets (see the discussion after Proposition \ref{prop:huber-adv} and Table \ref{tab:required-info}).

We use the squared loss $f(z,(\xi,y))=(y-\xi^\top z)^2$ on $\cX =[-1,1]^5\times[-3,3]$, with $\cZ=\{z\in\bR^5:\|z\|_2\leq3\}$.
$\train$ is generated by $\xi\sim\mathrm{U}([-0.8,0.8]^5)$ and $y=\xi^\top z_0+\eta$, where $\|z_0\|_2=1.2$ and $\eta\sim\mathcal N(0,0.4^2)$, conditioned on $|y|\leq2.5$. We use $n=100$,  30 independent training replications and a product of unit-variance Mat\'ern-$3/2$ kernels. Full experimental details are provided in Appendix \ref{app:sec:expB}.
Under \ref{cont:huber}, contaminated covariates follow $\xi_C\sim\mathrm{U}([0.9,1]^5)$, with responses shifted downward by one unit relative to the train regression function. The test distribution translates the first covariate by 0.1 and uses coefficient $0.4 z_0$, giving an \ref{shift:geom}-MMD shift. We call this shift \emph{aligned} because the test regression coefficient points in the same direction but has a smaller norm than the train. 
% decreasing from \(1.2\) to \(0.48\). 
In this example, increasing the MMD radius primarily shrinks the fitted coefficient towards zero, and this robustification is favourable for a test distribution generated using a smaller coefficient.

We compare ERM with MMD-DRO using the four radii $\widehat\rho_{\mathrm{CV}},
\widehat\rho_{\mathrm{CV}}+\rho_C,
\widehat\rho_{\mathrm{CV}}+\rho_S,
\widehat\rho_{\mathrm{CV}}+\rho_C+\rho_S$,
where $\widehat\rho_{\mathrm{CV}}$ is selected by CV as described in Appendix \ref{app:sec:cv}.
\begin{figure}[t]
    \centering
\includegraphics[width=0.6\linewidth]
    {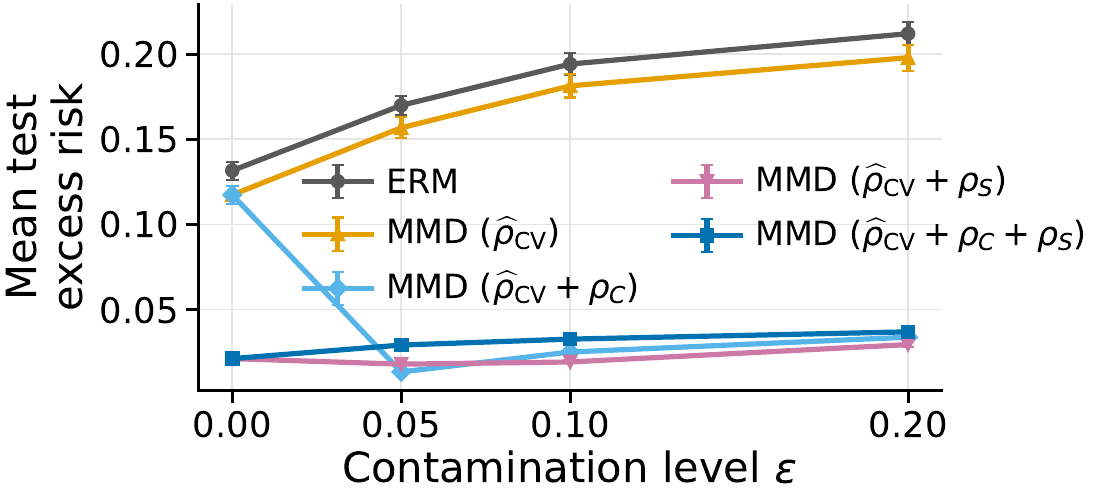}
    \caption{Mean target excess risk under \ref{cont:huber} contamination and the aligned \ref{shift:geom} ($\MMD_k$) shift. 
    }
    \label{fig:regression-inflation}
\end{figure}
In Figure \ref{fig:regression-inflation}, the fully inflated estimator remains stable as contamination increases: its mean excess risk ranges from 0.029 to 0.037 over $\epsilon \in \{0.05,0.1,0.2\}$, compared with 0.170-0.212 for ERM and 0.157-0.198 for MMD-DRO using only $\widehat{\rho}_{\mathrm{CV}}$. 
However, MMD-DRO with the fully inflated radius is not uniformly optimal, as adding only $\rho_C$ or $\rho_S$ often gives lower risk. This is likely because in this aligned construction, both $\rho_C$ and $\rho_S$ move the decision in a similar conservative direction, so their combined effect can be overly conservative. 

These benefits, however, depend on this alignment, which is not encoded by the radius.
In Appendix \ref{app:sec:misaligned}, we further consider an \ref{shift:geom}-MMD shift that increases the target regression coefficient norm and an \ref{shift:density-band} shift. In both cases, radius inflation continues to shrink the fitted decision towards zero, but this movement is no longer aligned with the target optimum and can lead to substantial conservativeness.

\paragraph{Comparison with OR-WDRO}
We next compare MMD-DRO with OR-WDRO \citep{nietert2023outlier}, which is tailored to contamination combined with a Wasserstein shift. To give both methods the same information, we use the same train distribution, loss, decision set and $n=100$ as above, and consider an \ref{shift:geom}-$W_1$ shift in which $\test$ is the push-forward of the clean $\train$ under $(\xi,y) \mapsto (\xi, 0.7y)$, with contamination level $\epsilon = 0.1$. The $W_1$-shift budget is then $\rho_0 = W_1(\train,\test) = 0.3\,\bE_{\train}|y| \approx 0.165$, and is computed from the known train model.
Under \ref{cont:huber}, observations are replaced by outliers near a corner of the domain, as above, while under \ref{cont:adv}, $\lfloor \epsilon n \rfloor$ observations are replaced by the maximiser of the loss at $z_0$ over $\cX$. Both lie within the contamination model of OR-WDRO.
Both methods are given $\epsilon$ and $\rho_0$, and each converts them into its own radius, added to a sampling radius selected by CV. For MMD-DRO, the radius is $\widehat\rho_{\mathrm{CV}} + \epsilon\sqrt{2} + \rho_S$, where $\rho_S = \sqrt{12/5}\,\rho_0 \approx 0.255$ follows from Proposition \ref{prop:geom} for the product Matérn kernel. For OR-WDRO, we use the tractable reformulation of \citet[Theorem 2]{nietert2023outlier} with $p=1$, contamination fraction $\epsilon$ and radius $\widehat\rho_{\mathrm{CV}} + \rho_0$. Full details are given in Appendix \ref{app:sec:orwdro}.
Table \ref{tab:orwdro} reports the mean excess risk over 30 replications. As expected, OR-WDRO is substantially less conservative than MMD-DRO under \ref{cont:huber}, where its geometry matches the shift: the MMD-DRO radius pushes the fitted coefficient close to zero, and MMD-DRO is outperformed even by ERM in this setting. Under \ref{cont:adv}, the two methods perform similarly and both are far better than ERM. We note that this shift rewards shrinkage, since the test-optimal coefficient $0.7z_0$ moves towards zero. 
This example further illustrates the generality versus conservativeness tradeoff. Although MMD-DRO performs worse than OR-WDRO in the \ref{cont:huber}/\ref{shift:geom}-$W_1$ case, in many of the other settings of Table \ref{tab:radii}, for example when an MMD or density-band shift budget is provided, OR-WDRO, or other specialised methods, do not provide a way to translate this information into a Wasserstein shift budget, whereas MMD-DRO can be applied directly.
\begin{table}[t]
\caption{Mean test excess risk over 30 replications under the \ref{shift:geom}-$W_1$ shift $y \mapsto 0.7y$ with contamination level $\epsilon=0.1$. Standard errors are at most $0.004$, except for ERM under \ref{cont:adv} ($0.008$).}
\label{tab:orwdro}
\centering
\begin{tabular}{lcc}
\toprule
Method & \ref{cont:huber} + shift & \ref{cont:adv} + shift \\
\midrule
ERM & 0.077 & 0.480 \\
MMD-DRO & 0.132 & 0.172 \\
OR-WDRO & 0.035 & 0.173 \\
\bottomrule
\end{tabular}
\end{table}

\section{Conclusion}
We have shown that a single excess-risk bound for MMD-DRO covers Huber and adversarial contamination and multiple distribution shifts for arbitrary $\train$ and $\test$ distributions falling into these settings. The explicit radius provided can be plugged in when the constants entering Table \ref{tab:radii} are known or can be estimated, or as a certificate of what a chosen radius protects against. We expect the latter to be more useful to practitioners.

Generality, however, can come at the cost of conservativeness. Our constants in Table \ref{tab:radii} offer a worst-case bound over all contaminating distributions and all shifts of a given size, and the ball-nature of the ambiguity set does not take into account the shift direction. Sharper constants for specific families of contamination or shift, or ones adapted to the geometry of the loss, would narrow this gap without changing the formulation. A second direction concerns the kernel: $\rho_C$ and $\rho_S$ depend on it only through $K$, the CME operator norm and, in the translation-invariant case, the curvature of $k_0$, so how best to choose $k$ for a given contamination or shift setting remains an interesting direction for future work.

\subsubsection*{Acknowledgements}
CD and FXB were supported by the EPSRC grant [EP/Y022300/1].

\bibliography{arxiv/refs}
\bibliographystyle{apalike}

\appendix

\newpage
{
\begin{center}
\Large
    \textbf{Appendix}
\end{center}
}

The Appendix is organised as follows. In Appendix \ref{app:sec:background} we give some additional details on other distances and divergences apart from the MMD and some further related work. 
Appendix \ref{app:sec:proofs} contains proofs of all theoretical results, and Appendix \ref{app:exps} provides additional experimental details and results.

\section{Additional background details} \label{app:sec:background}
We first provide formal definitions to the $p-$Wasserstein distance, total variation distance and the Kullback-Leibler divergence in Section \ref{app:sec:defs}. We then provide some additional insights on related work in Section \ref{app:sec:other-related}.
\subsection{Additional definitions} \label{app:sec:defs}
\subsubsection{$p-$Wasserstein distance}
\label{app:wasserstein}
For any $p \geq 1$, the $p$-Wasserstein distance between probability measures $P_1$ and $P_2$ is an optimal transport metric which measures the minimum cost needed to transport the probability mass from $P_1$ to $P_2$ and is defined for metric $c: \cX \times \cX \rightarrow [0, \infty)$ as:
\begin{align*}
    W_p(P_1, P_2) := \inf_{\mu \in \cH(P_1, P_2)} \left( \int_{\cX^2} c(x, x^\prime)^p \mu(dx, dx^\prime) \right)^{\frac{1}{p}}
\end{align*}
where $\cH(P_1, P_2)$ denotes the space of probability measures on $\cX \times \cX$ with marginals $P_1$ and $P_2$. For $W_p$ to be finite we assume $P_1, P_2 \in \cQ_{p}(\cX) := \{P \in \cP(\cX): \int_{\cX} c(x, x^\prime)^p P(d x) < \infty \forall x^\prime \in \cX\}$.
\subsubsection{Total Variation distance}
For probability measures $P_1,P_2$ on a common measurable space ($\cX$, $\mathcal{F}$), their total variation (TV) distance is
\begin{align} \label{eq:tv}
\TV(P_1,P_2)
:= \sup_{A\in\cF} |P_1(A)-P_2(A)|
=\frac12 \sup_{\|g\|_{\infty} \leq 1} \left|\int_{\cX}g d(P_1-P_2) \right|.
\end{align}
% where $p_1:=dP_1/d(P_1+P_2)$, and
% $p_2:=dp_2/d(P_1+P_2)$. 
\subsubsection{Kullback-Leibler divergence}
For probability measures $P_1,P_2$ on a common measurable space, their Kullback-Leibler (KL) divergence is
\[
\KL(P_1||P_2)
:=
\begin{cases}
\displaystyle
\int \log\!\left(\frac{dP_1}{dP_2}\right)\,dP_1,
& P_1\ll P_2,\\[1ex]
+\infty,
& \text{otherwise}.
\end{cases}
\]
where $P_1 \ll P_2$ denotes the case when $P_1$ is absolutely continuous with respect to $P_2$.

\subsection{Other related work} \label{app:sec:other-related}
A related line of work considers contamination in DRO, albeit in different settings than the ones considered here. For example, several approaches based on the Total Variation contamination models focus on robustness to outliers affecting the target distribution rather than corruption of the observed training sample \citep{chen2026bulk, fontem2025distributionally}. Another recent direction by \cite{blanchet2024automatic} departs from the classical min-max DRO paradigm and suggests a min-min formulation, which based on optimal transport performs a data-cleaning step prior to optimisation. This type of approach is closely related to Distributionally Favourable Optimisation \citep{jiang2024distributionally} which focuses on the same philosophy, also discussed by \cite{Blanchet2025}.
However, these approaches are not designed to simultaneously account for contamination in the observed data and distributional uncertainty in the test distribution.

\section{Proof of theoretical results}
\label{app:sec:proofs}
\subsection{The Wasserstein Constant for the RBF Kernel}
\label{app:rbf-constant}

Proposition \ref{prop:geom} requires the constant $C_k = \sqrt{\lambda_{\max}(-\nabla^2 k_0(0))}$ for a translation-invariant
kernel $k(x,x') = k_0(x-x')$. We compute it for the RBF kernel
$k_\sigma(x,x') := \exp\big(-\tfrac{1}{2\sigma^2}\|x-x'\|^2\big)$, for which $k_0(u) = \exp\big(-\|u\|^2/(2\sigma^2)\big)$ and $K = k_0(0) = 1$.

Differentiating once gives
$\nabla k_0(u) = -\sigma^{-2} u \, k_0(u)$, and differentiating again,
\begin{equation*}
  \nabla^2 k_0(u)
  = -\sigma^{-2} k_0(u) I_{d_\cX} - \sigma^{-2} u \nabla k_0(u)^\top
  = \Big(\frac{u u^\top}{\sigma^{4}} - \frac{I_{d_\cX}}{\sigma^{2}}\Big) k_0(u).
\end{equation*}
Evaluating at $u = 0$, where $k_0(0) = 1$, leaves $\nabla^2 k_0(0) = -\sigma^{-2} I_{d_\cX}$, so that
$-\nabla^2 k_0(0) = \sigma^{-2} I_{d_\cX}$ and $\lambda_{\max}(-\nabla^2 k_0(0)) = \sigma^{-2}$. Hence $C_{k_\sigma} = \sigma^{-1}$ and Proposition \ref{prop:geom} gives $\rho_S = \frac{\rho_0}{\sigma}$.

\subsection{Proof of Theorem \ref{thm:general}}
\label{app:proof-thm-gen}
First, we present a lemma which gives a finite sample concentration result for the MMD. The result is obtained from Lemma 1 in \cite{briol2019statistical} with a small change leading to a slightly smaller constant. We include the full proof for completeness.
\begin{lemma}[Adapted from \citet{briol2019statistical}, Lemma 1] \label{lem:mmd-conc}
Let $x_{1:n} \simiid P^{\otimes n}$  and denote the empirical measure by $P_n := \frac{1}{n} \sum_{i=1}^n \delta_{x_i}$. Suppose Assumption \ref{as:kernel} holds. Then for any $\delta \in (0,1)$ we have that with probability at least $1-\delta$:
\begin{align*} 
 \MMD_k(P, P_n) \leq \sqrt{\frac{K}{n}}  \left(1+ \sqrt{2\log(1/\delta)}\right).
\end{align*}
\end{lemma}
\begin{proof}
    Write $g(x_1,\dots,x_n) := \mathrm{MMD}_k(P,P_n) =
\|\mu_{P_n} - \mu_P\|_{k}$, where
$\mu_{P_n} = \tfrac{1}{n}\sum_{i=1}^{n} k(x_i,\cdot)$. 
The elements
$h_i := k(x_i,\cdot) - \mu_P \in \mathcal{H}_k$, $i=1,\dots,n$, are iid with $\bE_{x_i\sim P}[h_i] = \bE_{x_i \sim P}[k(x_i,\cdot)] - \mu_P = 0$ 
and $\mu_{P_n} - \mu_P = \tfrac{1}{n}\sum_{i=1}^{n}h_i$.
Hence, by independence and the reproducing property,
\begin{equation*}
  \mathbb{E}\Big[\|\mu_{P_n} - \mu_P\|_{k}^2\Big]
  = \frac{1}{n^2}\sum_{i,j=1}^{n}
    \mathbb{E}\big[\langle h_i, h_j \rangle_{\mathcal{H}_k}\big]
  = \frac{1}{n}\,\mathbb{E}\big[\|h_1\|_{k}^2\big]
  = \frac{1}{n}\Big(\mathbb{E}[k(X,X)] - \|\mu_P\|_{k}^2\Big)
  \leq \frac{K}{n},
\end{equation*}
where the cross terms vanish for $i \neq j$, and the final inequality uses
$\mathbb{E}[k(X,X)] \leq K$ together with $\|\mu_P\|_{k}^2 \geq 0$.
By Cauchy-Schwartz inequality,
\begin{equation}
\label{eq:mmd-expectation}
  \mathbb{E}[g] \;\leq\;
  \Big(\mathbb{E}\big[\|\mu_{P_n} - \mu_P\|_{k}^2\big]\Big)^{1/2}
  \;\leq\; \sqrt{\frac{K}{n}}.
\end{equation}

We verify that $g$ has bounded differences. Fix
$i$ and let $x_i'$ replace $x_i$, denoting by $\mu_{P_n'}$ the resulting
empirical embedding. By the reverse triangle inequality,
\begin{equation*}
  \big| g(x_1,\dots,x_i,\dots,x_n) - g(x_1,\dots,x_i',\dots,x_n) \big|
  \;\leq\; \big\|\mu_{P_n} - \mu_{P_n'}\big\|_{k}
  = \frac{1}{n}\big\|k(x_i,\cdot) - k(x_i',\cdot)\big\|_{k}
  \;\leq\; \frac{2\sqrt{K}}{n},
\end{equation*}
where the last step follows from
$\|k(x,\cdot)\|_{k} = \sqrt{k(x,x)} \leq \sqrt{K}$ and the triangle
inequality. McDiarmid's inequality therefore gives, for any $t > 0$,
\begin{equation*}
  \mathbb{P}\big( g \geq \mathbb{E}[g] + t \big)
  \;\leq\; \exp\left(
    \frac{-2t^2}{\sum_{i=1}^{n}\big(2\sqrt{K}/n\big)^2}
  \right)
  = \exp\left(-\frac{n t^2}{2K}\right).
\end{equation*}
Setting the right-hand side equal to $\delta$ gives
$t = \sqrt{K/n}\,\sqrt{2\log(1/\delta)}$, so that with probability at least
$1-\delta$,
\begin{equation}
\label{eq:mmd-mcdiarmid}
  g \;\leq\; \mathbb{E}[g] + \sqrt{\frac{K}{n}}\sqrt{2\log(1/\delta)}.
\end{equation}
Combining \eqref{eq:mmd-expectation} and \eqref{eq:mmd-mcdiarmid} yields the
claim.
\end{proof}    
We are now ready to prove the theorem.
\begin{proof}
We first prove the inclusion of $\test$ in the ambiguity set with high probability. 
We consider the two conditions of the theorem separately:
\begin{enumerate}
    \item[i)] $\MMD_k(\train,\traincont) \leq \rho_C:$
    In this case, $\traincontn$ is the empirical measure of $n$ iid draws from $\traincont$, so by Lemma \ref{lem:mmd-conc}, with probability at least $1-\delta$,
    \begin{align}\label{eq:finite-sample-mmd-bound-cont}
        \MMD_k(\traincont, \traincontn) \leq \sqrt{\frac{K}{n}}(1 + \sqrt{2\log(1/\delta)}).
    \end{align}
    Using the triangle inequality, Equation (\ref{eq:finite-sample-mmd-bound-cont}) and the conditions of the theorem, it follows that with probability at least $1-\delta$:
\begin{align}
    \MMD_k(\test,\traincontn) &\leq \MMD_k(\test, \train) + \MMD_k(\train, \traincont) + \MMD_{k}(\traincont,\traincontn) \\
    &\leq \rho_S + \rho_C + \frac{\sqrt{K}}{\sqrt{n}}(1 + \sqrt{2\log(1/\delta)}).
\end{align}
\item[ii)] $\MMD_k(\trainn,\traincontn) \leq \rho_C:$ In this case, $\trainn$ is the empirical measure of the clean sample $x_{1:n} \simiid \train$, so by Lemma \ref{lem:mmd-conc}, with probability at least $1-\delta$,
    \begin{align}\label{eq:finite-sample-mmd-bound}
        \MMD_k(\train, \trainn) \leq \sqrt{\frac{K}{n}}(1 + \sqrt{2\log(1/\delta)}).
    \end{align}
    Similarly, using the triangle inequality, Equation (\ref{eq:finite-sample-mmd-bound}) and the conditions of the theorem, it follows that with probability at least $1-\delta$:
\begin{align}
    \MMD_k(\test,\traincontn) &\leq \MMD_k(\test, \train) + \MMD_k(\train, \trainn) + \MMD_{k}(\trainn,\traincontn) \\
    &\leq \rho_S + \rho_C + \frac{\sqrt{K}}{\sqrt{n}}(1 + \sqrt{2\log(1/\delta)}).
\end{align}
\end{enumerate}
    
Therefore, in both cases, for $\rho = \rho(\delta,n)$, 
\begin{align} \label{eq:inclusion}
    \test \in \cB_{\rho,k}(\traincontn) \quad \text{w.p.} \quad 1-\delta.
\end{align}

We are now ready to prove the excess risk bound. Note that with probability at least $1-\delta$ we have:  
    \begin{align*}
        &\cR(z^{n,\rho}; \test) - \cR(z^\star; \test) \\
        &\quad \overset{(i)}{=} \bE_{X\sim \test}[f(z^{n,\rho}, X)] - \bE_{X\sim \test}[f(z^\star, X)] \\
        &\quad \overset{(ii)}{\leq} \sup_{Q \in \cB_{\rho, k}(\traincontn)} \bE_{X \sim Q}[f(z^{n,\rho}, X)] - \bE_{X\sim \test}[f(z^\star, X)] \\
        & \quad \overset{(iii)}{\leq} \sup_{Q \in \cB_{\rho, k}(\traincontn)} \bE_{X \sim Q}[f(z^\star, X)] - \bE_{X\sim \test}[f(z^\star, X)] \\
        % &\quad \leq \sup_{\bQ \in \cP_k(\Xi): \MMD(\bQ, \bP) \leq ? + \epsilon \sqrt{2K} + C\rho} \bE_{\bQ}[f(x^\star, \xi)] - \bE_{\bP}[f(x^\star, \xi)] \\
        &\quad \overset{(iv)}{=} \sup_{Q \in \cB_{\rho,k}(\traincontn)} \left< f(z^\star, \cdot), \mu_{Q} - \mu_{\test}\right>_{\cH_k} \\
        &\quad \overset{(v)}{\leq} \sup_{Q \in \cB_{\rho,k}(\traincontn)} \| f(z^\star, \cdot) \|_{k} \| \mu_{Q} - \mu_{\test} \|_{k} \\
        &\quad \overset{(vi)}{\leq} 2 \rho(\delta,n) \|f(z^\star, \cdot) \|_{k}
    \end{align*}
    where (i) follows from the definition of $\cR$, (ii) follows from Equation (\ref{eq:inclusion}), (iii) follows from the definition of $z^{n,\rho}$ as the DRO objective minimiser, (iv) follows from the reproducing property, (v) follows from the Cauchy-Schwarz inequality, and (vi) holds since for all $Q \in \cB_{\rho,k}(\traincontn)$ it follows by the triangle inequality that: 
    \begin{align*}
        \|\mu_{Q} - \mu_{\test} \|_{k} \leq \| \mu_{Q} - \mu_{\traincontn} \|_{k} + \| \mu_{\traincontn} - \mu_{\test} \|_{k} \leq 2 \rho(\delta,n).
    \end{align*}
\end{proof}

\subsection{Proofs of Propositions of Section \ref{sec:special-cases}} \label{app:corollaries}
\subsubsection{Proof of Proposition \ref{prop:huber-adv}} \label{app:proof-cont}
\begin{proof}
     We first start from the Huber contamination model \ref{cont:huber}. In particular, from \cite{cherief2022finite}, Lemma 3.3 we have that:
        \begin{align*}
            \MMD_k(\train, \traincont) \leq 2 \epsilon \sqrt{K}. 
        \end{align*}
If $k$ is pointwise nonnegative, the reproducing property gives 
\begin{align}\label{eq:nonneg}
\|k(x,\cdot)-k(x',\cdot)\|_{k}^2
=k(x,x)+k(x',x')-2k(x,x')
\leq 2K.
\end{align}
Therefore, for independent $X\sim \train$ and $X^\prime\sim F$, linearity of the kernel mean embedding and Jensen’s inequality yield
\begin{align*}
    \MMD_k(\train,\traincont)
    &=\epsilon\|\mu_{\train}-\mu_F\|_{k}\\
    &=\epsilon \|\bE_{X\sim \train}[k(X,\cdot)]-\bE_{X^\prime \sim F}[k(X^\prime,\cdot)]\|_{k}\\
    &\leq\epsilon \bE_{X\sim \train, X^\prime \sim F}\left[\|k(X,\cdot)-k(X^\prime,\cdot)\|_{k} \right]\\
    &\leq\epsilon \sqrt{2K}.
\end{align*}

    We now move to the adversarial contamination model \ref{cont:adv}. 
    Due to the nature of this contamination acting on the finite sample rather than on the distribution level, we bound the MMD between the empirical measures $\trainn$ and $\traincontn$ (rather than $\train$ and $\traincont$). 
    
    Let $S$ denote the index set of points the adversary corrupts with $|S| \leq \lfloor \epsilon n \rfloor$. Define the contaminated sample coordinate-wise by $\tilde{x}_i = x_i$ for $i \notin S$ and $\tilde{x}_i = x_i^\prime$ for $i \in S$, where $x_i^\prime$, $i \in S$, are the arbitrary points chosen by the adversary. Then 
    \begin{align*}
        \MMD_k(\trainn, \traincontn) &= \left\|
            \mu_{\trainn} - \mu_{\traincontn}
        \right\|_{k} \\
        &= \left\|
            \frac{1}{n}\sum_{i=1}^n (k(x_i,\cdot) - k(\tilde{x}_i,\cdot))
        \right\|_{k} \\
        &= \frac{1}{n} \left\| \sum_{i \in S} (k(x_i,\cdot) - k(x^\prime_i,\cdot))\right\|_{k}\\
        &\leq \frac{1}{n} \sum_{i \in S}(\|k(x_i,\cdot)\|_{k} + \|k(x^\prime_i,\cdot)\|_{k}) \\
        &\leq \frac{|S| 2\sqrt{K}}{n} \\
        &\leq 2 \epsilon \sqrt{K}
    \end{align*}
where the first inequality follows from the triangle inequality, the second inequality follows from Assumption \ref{as:kernel} and the last inequality follows from the fact that $|S| \leq \epsilon n$.

Similarly, in the case $k$ is pointwise nonnegative we can obtain the sharper bound: 
    \begin{align*}
        \MMD_k(\trainn, \traincontn) &= \left\|
            \mu_{\trainn} - \mu_{\traincontn}
        \right\|_{k} \\
        &= \left\|
            \frac{1}{n}\sum_{i=1}^n (k(x_i,\cdot) - k(\tilde{x}_i,\cdot))
        \right\|_{k} \\
        &= \frac{1}{n} \left\| \sum_{i \in S} (k(x_i,\cdot) - k(x^\prime_i,\cdot))\right\|_{k}\\
        &\leq \frac{1}{n} \sum_{i \in S}\left\|k(x_i,\cdot) - k(x^\prime_i,\cdot) \right\|_{k} \\
        &\leq \frac{|S| \sqrt{2K}}{n} \\
        &\leq  \epsilon \sqrt{2K}
    \end{align*}
where the first inequality follows from the triangle inequality in $\cH_k$ and the second follows from taking the square root of (\ref{eq:nonneg}) termwise.
\end{proof}

\subsubsection{Proof of Proposition \ref{prop:geom}} \label{app:proof-geom}
\begin{proof}
    The result for the case $D_S=\MMD_k$ follows directly from the setting definition and Theorem \ref{thm:general}.

    For the case $D_S = \TV$, for every $x \in \cX$ write $\phi(x) \in \cH_k$ for the canonical feature map. If $f \in \cH_k$ then by Cauchy-Schwarz and Assumption \ref{as:kernel} we have 
    \begin{align*}
        |f(x)| = |\left<f,\phi(x)\right>| \leq \| f\|_{k}\|\phi(x)\|_{k} = \| f\|_k \sqrt{k(x,x)} \leq \|f\|_k \sqrt{K}.
    \end{align*}
    Hence, $\sup_{x \in \cX}|f(x)| \leq \sqrt{K} \|f\|_{k}$. By the Integral Probability Metric representation of the TV (\ref{eq:tv}) we have:
    \begin{align*}
        \TV(\train,\test) = \frac{1}{2} \sup_{\|g\|_{\infty}\leq 1} \left|\int_{\cX} g d(\train-\test) \right|.
    \end{align*}
For any $f \in \cH_k$ with $\|f\|_{k} \leq 1$ we have $\left\|\frac{f}{\sqrt{K}} \right\|_{\infty} \leq 1$. Therefore, 
\begin{align*}
    \left|\int_{\cX} f d(\train-\test) \right| = \sqrt{K} \left|\int_{\cX} \frac{f}{\sqrt{K}} d(\train-\test) \right| \leq 2\sqrt{K} \TV(\train,\test)
\end{align*}
and therefore
\begin{align}\label{eq:mmd-tv-bound}
    \MMD_k(\train,\test) := \sup_{\|f\|_k \leq 1} \left| \int_{\cX} f d(\train-\test) \right| \leq 2\sqrt{K} \TV(\train,\test) 
\end{align}
and it follows that $\MMD_k(\train,\test) \leq 2 \sqrt{K} \rho_0$.
For the case $D_S(\train,\test) = \KL(\train||\test)$, Pinsker's inequality \citep[see][Lemma 2.5]{tsybakov2009introduction} applied to (\ref{eq:mmd-tv-bound}) gives:
\begin{align} \label{eq:mmd-kl-bound}
    \MMD_k(\train,\test) \leq 2 \sqrt{K} \TV(\train,\test) \leq 2 \sqrt{K} \sqrt{\frac{1}{2} \KL(\train || \test)},
\end{align}
and it hence follows that $\MMD_k(\train,\test)  \leq \sqrt{2K\rho_0}$.
    Finally, for the case $D_S = W_p$ notice that  from Proposition 2 and Corollary 3 in \cite{vayer2023controlling}, it follows that:
\begin{align} \label{eq:ineq}
    \forall p \in [1, \infty), \forall \pi, \pi^\prime \in \cQ_p(\cX), \MMD_{k}(\pi, \pi^\prime) \leq C_k W_p(\pi, \pi^\prime)
\end{align}
where $C_k := \sqrt{\lambda_{max} (- \nabla^2 k_0(0)) }$. We hence have:
    \begin{align} \label{eq:mmd-bound-was}
        \MMD_k(\test, \train) \leq C_k W_p(\train, \test) \leq C_k \rho_0.
    \end{align}
\end{proof}
\subsubsection{Proof of Proposition \ref{prop:density-band}} \label{app:proof-band}
\begin{proof}
Write $\Delta := \trainp - \testp$ and let $A := \{x \in \cX: \Delta(x) > 0\}$. By \ref{shift:density-band} we have $-\gamma_U(x) \leq \Delta(x) \leq \gamma_L(x)$ for a.e. $x \in \cX$, and since $\trainp$ and $\testp$ are densities, $\Delta$ is integrable with $\int_{\cX} \Delta(x) dx = 0$. We first bound $\int_\cX |\Delta|$. Since $\int_\cX \Delta(x) dx = 0$, the positive and negative part of $\Delta$ carry equal mass, so 
\begin{align}\label{eq:partition}
    \int_A \Delta(x) dx = \int_{A^c} (-\Delta(x)) dx = \frac{1}{2} \int_{\cX}|\Delta(x)| dx.
\end{align}
We now bound $ \int_A \Delta(x) dx$. Using $0 < \Delta \leq \gamma_L$ on $A$ gives 
\begin{align}\label{eq:lower}
     \int_A \Delta(x) dx \leq \int_A \gamma_L(x) dx \leq \Gamma_L
\end{align}
 and using $0 \leq -\Delta \leq \gamma_U$ on $A^c$ gives  
 \begin{align}\label{eq:upper}
     \int_A \Delta(x) dx = \int_{A^c} (-\Delta(x)) dx\leq \int_{A^c} \gamma_U(x) dx \leq \Gamma_U.
 \end{align}
Hence, combining (\ref{eq:partition}),(\ref{eq:lower}) and (\ref{eq:upper}) gives
\begin{align}\label{eq:min}
    \int_{\cX} | \Delta(x) | dx = 2  \int_A \Delta(x) dx \leq 2 \min\{\Gamma_L, \Gamma_U\}.
\end{align}
The two bounds in (\ref{eq:lower}) and (\ref{eq:upper}) each use a single side of the band. Alternatively, writing $\int_{\cX}|\Delta|$ as the sum of its contributions over $A$ and $A^c$ and bounding each by the corresponding side of the band gives
\begin{align}\label{eq:deltabound}
    \int_{\cX} |\Delta(x)| dx &= \int_A \Delta(x) dx + \int_{A^c}(-\Delta(x)) dx \\
    &\leq \int_A \gamma_L(x) dx + \int_{A^c} \gamma_U(x) dx \\
    &\leq \int_{\cX} \max\{\gamma_L(x), \gamma_U(x)\} dx
\end{align}
since $A$ and $A^c$ partition $\cX$.
Combining (\ref{eq:min}) and (\ref{eq:deltabound}) and taking the smaller of the two bounds, by the definition of $\gamma_0$, we obtain
\begin{align}\label{eq:finalgamma0bound}
    \int_{\cX} |\Delta(x)|dx \leq \gamma_0.
\end{align}
Now by Assumption \ref{as:kernel} and the Cauchy-Schwarz inequality in $\cH_k$, for all $x,x^\prime \in \cX$, 
\begin{align}\label{eq:kernelbound}
    |k(x,x^\prime)| = |\left< k(x,\cdot),k(x^\prime,\cdot)\right>_{\cH_k}| \leq \sqrt{k(x,x)k(x^\prime,x^\prime)} \leq K.
\end{align}
Combining (\ref{eq:finalgamma0bound}) and (\ref{eq:kernelbound}) we have:
    \begin{align*}
            \MMD^2_k(\train, \test) &= \int_{\cX} \int_{\cX} k(x, x^\prime) \trainp(x) \trainp(x^\prime) d x d x^\prime - 2 \int_{\cX} \int_{\cX} k(x, x^\prime) \trainp(x) \testp(x^\prime) d x d x^\prime \\
            &\quad \quad + \int_{\cX} \int_{\cX} k(x, x^\prime) \testp(x) \testp(x^\prime) d x d x^\prime \\
            &= \int_{\cX} \int_{\cX} k(x, x^\prime) (\trainp(x) - \testp(x)) (\trainp(x^\prime) - \testp(x^\prime)) d x d x^\prime \\
            &\leq \int_{\cX} \int_{\cX} |k(x, x^\prime)| |\Delta(x)| |\Delta(x^\prime)| d x d x^\prime \\
            % &\leq \int_{\cX} \int_{\cX} | k(x, x^\prime) | \gamma(x) \gamma(x^\prime) d x d x^\prime \\
            &\leq K \left(\int_{\cX} |\Delta(x)| d x \right)^2 \\
            &\leq K \gamma_0^2.
        \end{align*}

Hence, we obtain $\MMD_k(\train, \test) \leq  \gamma_0\sqrt{K}$. 
\end{proof}

\subsection{Covariate shift results}
\label{app:sec:cov}
We now formally state the results for the \ref{shift:cov} setting.
\begin{proposition} \label{prop:cov}
    Suppose \ref{shift:cov} and Assumption \ref{as:kernel} hold. Then: 
    \begin{itemize}
        \item If $D_S(\trainxi,\testxi) := \TV(\trainxi,\testxi)$ we have $\MMD_k(\train,\test) \leq \rho_S$ with $\rho_S = 2 \sqrt{K} \rho_0$.
         \item If $D_S(\trainxi,\testxi) := \KL(\trainxi||\testxi)$, we have $\MMD_k(\train,\test) \leq \rho_S$ with $\rho_S = \sqrt{2K \rho_0}$.
     \end{itemize}

    Moreover, suppose $k=k_\Xi \otimes k_Y$, where $k_\Xi$ and $k_Y$ are bounded continuous kernels on $\cS \times \cS$ and $\cY \times \cY$ respectively, so that Assumption \ref{as:kernel} holds with $K = K_\Xi K_Y$. Write $k^2_\Xi(\xi,\xi^\prime) := k_\Xi(\xi,\xi^\prime)^2$. Assume further that $P_{Y\mid\Xi=\xi}$ admits a bounded linear conditional mean embedding operator, i.e $\exists C_{Y \mid \Xi} : \mathcal{H}_{k_\Xi} \rightarrow \mathcal{H}_{k_Y}$, such that $C_{Y\mid \Xi} k_\Xi(\xi,\cdot) = \mu_{P_{Y\mid\Xi =\xi}}$ for all $\xi \in \cS$ and $\| C_{Y\mid\Xi}\|_o < \infty$ (where $\|\cdot\|_o$ denotes the operator norm). Then:
    \begin{itemize}
        \item If $D_S(\trainxi,\testxi):=\MMD_{k^2_\Xi}(\trainxi,\testxi)$, we have $\MMD_k(\train,\test) \leq \rho_S$ with $\rho_S = \rho_0\|C_{Y\mid\Xi}\|_o$ .
        \item If $D_S(\trainxi,\testxi) := W_p(\trainxi,\testxi)$ for some $p \geq 1$ with Euclidean cost, $\trainxi,\testxi \in \cQ_p$ (see Section \ref{app:wasserstein}) and $k_\Xi(\xi,\xi^\prime) = k_0(\xi-\xi^\prime)$ for a continuous, real-valued, positive definite $k_0$ that is twice differentiable at the origin, then
    $\MMD_k(\train,\test) \leq \rho_S$ with $\rho_S = \rho_0\sqrt{2 k_0(0)\lambda_{\text{max}}(-\nabla^2 k_0(0))}\|C_{Y\mid\Xi}\|_o$.
    \end{itemize}
\end{proposition}

The two last results rely on bounding the MMD between the joint distributions $\train$ and $\test$ as a function of the distance between the marginal distributions $\testxi$ and $\trainxi$. To do this, we rely on the finiteness assumption about the operator norm of the conditional mean embedding operator $C_{Y\mid\Xi}$. This assumption is shown to be true for many commonly used models in \cite{alquier2024universal}, Section 2.4.
\begin{proof}
We first prove the $\TV$ and $\KL$ cases. Under \ref{shift:cov}, the training
and test distributions share a common conditional probability
kernel $\testyxi(dy) = \trainyxi(dy) := \kappa(dy\mid \xi)$, so that
\[
\train(d\xi,dy)
=
\trainxi(d\xi)\kappa(dy\mid\xi),
\qquad
\test(d\xi,dy)
=
\testxi(d\xi)\kappa(dy\mid\xi).
\]

For the case $D_S := \TV$, for any measurable $g: \cS \times \cY \to \bR$ satisfying $\|g\|_{\infty} \leq 1$ define its conditional average as:
\begin{align*}
    \bar{g}(\xi) := \int_{\cY} g(\xi,y) \kappa(dy|\xi)
\end{align*}
which also satisfies $\|\bar{g}\|_{\infty} \leq 1$ since $|\bar{g}(\xi)| = \left| \int_{\cY} g(\xi,y) \kappa(dy|\xi)\right| \leq \int_{\cY} |g(\xi,y)| \kappa(dy|\xi)\leq \int_{\cY} 1 \kappa(dy|\xi) =1$. 
Conversely, for any measurable
$h:\cS\to\bR$ with $\|h\|_{\infty} \leq 1$, define $g(\xi,y):=h(\xi)$. Then $\|g\|_\infty\le1$ and, since $\kappa(\mathcal Y\mid\xi)=1$, we have
 $\bar g(\xi) = \int_{\cY}h(\xi)\,\kappa(dy|\xi)= h(\xi)$. Thus, for every $g \in \{g: \cS \times \cY \to \bR: \|g\|_{\infty} \leq 1\}$ its conditional average  $\bar{g}$ is an element of $\{h: \cS \to \bR: \|h\|_{\infty} \leq 1\}$ 
 and every $h \in \{h: \cS \to \bR: \|h\|_{\infty} \leq 1\}$ 
can be written as the conditional average $\bar{g}$ of an element $g \in \{g: \cS \times \cY \to \bR: \|g\|_{\infty} \leq 1\}$.
Then using the definition in (\ref{eq:tv}) we obtain:
\begin{align*}
    \TV(\train,\test) &= \frac{1}{2} \sup_{\overset{g: \cS \times \cY \to \bR}{\|g\|_{\infty}\leq1} } \left|\int_{\cS\times\cY} g d(\train-\test) \right| \\
    &= \frac{1}{2} \sup_{\overset{g: \cS \times \cY \to \bR}{\|g\|_{\infty}\leq1}}
    \left|
    \int_{\cS} \left[\int_{\cY} g(\xi,y) \kappa(dy|\xi)\right] \trainxi(d\xi) - 
    \int_{\cS} \left[\int_{\cY} g(\xi,y) \kappa(dy|\xi)\right] \testxi(d\xi)
    \right| \\
    &= \frac{1}{2} \sup_{\overset{g: \cS \times \cY \to \bR}{\|g\|_{\infty}\leq1}} \left|
    \int_{\cS} \bar{g}(\xi) \trainxi(d\xi) -  \int_{\cS} \bar{g}(\xi) \testxi(d\xi)
    \right| \\
    &= \frac{1}{2} \sup_{\overset{h: \cS \to \bR}{\|h\|_{\infty}\leq1}} \left|
    \int_{\cS} h(\xi) \trainxi(d\xi) -  \int_{\cS} h(\xi) \testxi(d\xi)
    \right| \\
    &= \TV(\trainxi,\testxi).
\end{align*}
Consequently, the MMD-TV inequality in (\ref{eq:mmd-tv-bound}) gives
\[
\operatorname{MMD}_k(P^{\mathrm{train}},P^{\mathrm{test}})
\le
2\sqrt K\,
\operatorname{TV}(P^{\mathrm{train}},P^{\mathrm{test}}) = 2 \sqrt{K} \TV(\trainxi,\testxi)
\le
2\sqrt K\,\rho_0.
\]

For the case $D_S(\trainxi,\testxi) := \KL(\trainxi||\testxi)$, note first that the chain rule for the KL divergence \citep[][Theorem 5.3.2]{gray2011entropy} gives: 
\begin{align*}
    \KL(\train||\test) = \KL(\trainxi||\testxi) + \int_{\cS} \KL\left(\trainyxi || \testyxi\right) \trainxi(d\xi).
\end{align*}
Under \ref{shift:cov}, $\trainyxi = \testyxi$ so the second term vanishes and $\KL(\train||\test) = \KL(\trainxi||\testxi)$.
Thus, by the MMD-KL inequality in (\ref{eq:mmd-kl-bound}),
\[
\MMD_k(P^{\mathrm{train}},P^{\mathrm{test}})
\le
\sqrt{
2K\,\KL
(P^{\mathrm{train}}|| P^{\mathrm{test}})
}
= \sqrt{2K\KL(\trainxi||\testxi)}
\le
\sqrt{2K\rho_0}.
\]
Neither case requires the product-kernel or conditional
mean embedding assumptions used below.

We now proceed to the last two cases. By Lemma 2 of \cite{alquier2024universal}, we have that under the stated assumptions, 
    \begin{align} \label{eq:mmd-cov}
        \MMD_k(\train, \test) \leq \| C_{Y \mid \Xi} \|_o \MMD_{k^2_{\Xi}}(\trainxi, \testxi).
    \end{align}

    Therefore, in the case $D_S = \MMD_{k_\Xi^2}$, Equation (\ref{eq:mmd-cov}) yields: $\MMD_k(\train,\test) \leq \|C_{Y \mid \Xi}\|_o \rho_0$.

    In the case $D_S = W_p$, we apply Equation (\ref{eq:ineq}) to the kernel $k^2_\Xi$ on $\cS$. Note that $k^2_\Xi$ is translation invariant, $k^2_\Xi(\xi,\xi^\prime) = g_0(\xi-\xi^\prime)$ with $g_0 := k_0^2$, and $g_0$ is continuous, real-valued and positive definite (since it is a product of positive definite functions). Since $k_0$ is twice differentiable at the origin, so is $g_0$, and
    \begin{align*}
        \nabla^2g_0(u) = 2 \nabla k_0(u) \nabla k_0(u)^\top + 2k_0(u) \nabla^2 k_0(u).
    \end{align*}
    Positive definiteness gives $k_0(0) \geq |k_0(u)|$ for all $u$, so the origin is a maximum of $k_0$ and hence $\nabla k_0(0) = 0$. Evaluating at $u=0$ and using $\nabla k_0(0) = 0$ therefore gives $\nabla^2 g_0(0) = 2k_0(0) \nabla^2 k_0(0)$ so $\lambda_{\text{max}}(-\nabla^2g_0(0)) = 2k_0(0) \lambda_{\text{max}}(-\nabla^2k_0(0))$.
    Equation (\ref{eq:ineq}) applied to $k^2_\Xi$ then gives, for every $p \geq 1$, 
    \begin{align*}
        \MMD_k(\train,\test) &\leq \|C_{Y \mid \Xi}\|_o \MMD_{k_\Xi^2}(\trainxi,\testxi) \\
        &\leq \|C_{Y \mid \Xi}\|_o \sqrt{2 k_0(0) \lambda_{\text{max}}(-\nabla^2k_0(0))} W_p(\trainxi,\testxi) \\
        &\leq \|C_{Y \mid \Xi}\|_o \sqrt{2 k_0(0) \lambda_{\text{max}}(-\nabla^2k_0(0))}  \rho_0.
    \end{align*}
\end{proof}

\subsection{Information required to use Table \ref{tab:radii}} \label{app:required-info}
Table \ref{tab:required-info} lists, for each setting, the quantities the decision-maker must upper bound in order to compute $\rho_C$ and $\rho_S$ from Table \ref{tab:radii} (see the discussion at the end of Section \ref{sec:special-cases}).
\begin{table}[h]
\caption{Information required to compute $\rho_C$ and $\rho_S$ from Table \ref{tab:radii} in each setting.}
\label{tab:required-info}
\centering
\small
\begin{tabularx}{\textwidth}{@{}l >{\raggedright\arraybackslash}X@{}}
\toprule
\textbf{Setting} & \textbf{Required information} \\
\midrule
\ref{cont:huber} / \ref{cont:adv} & Upper bound $\bar\epsilon$ on the contamination level \\
\ref{shift:geom} & Upper bound $\rho_0$ on the corresponding discrepancy $D_S(\train,\test)$ between clean train and test distributions \\
\ref{shift:density-band} & Band functions $\gamma_L,\gamma_U$ and the integrals defining $\gamma_0$ \\
\ref{shift:cov} ($D_S = \TV$, $\KL$) & Bound $\rho_0$ on the discrepancy between the clean train and test covariate marginals \\
\ref{shift:cov} ($D_S = \MMD_{k_\Xi^2}$, $W_p$) & Bound $\rho_0$ on the discrepancy between the covariate marginals and a bound on the CME operator norm $\|C_{Y\mid\Xi}\|_o$ \\
\bottomrule
\end{tabularx}
\end{table}

\subsection{Minimax Lower Bound} 
\label{app:minimax}

We now prove the probability lower bound stated in Theorem \ref{thm:minimax}. 
The result is proved based on Le Cam's two-point method \citep[see][Lemma 15.9]{Wainwright_2019}. Intuitively, the argument constructs two admissible instances
$\mathcal I_1,\mathcal I_2$ whose observed-sample laws are difficult to distinguish, while their test distributions favour opposite decisions. If such an example can be found, then Le Cam's result allows us to obtain the desired lower bound. Instead of finding two examples by combining all sources of error, we first prove three lemmas which isolate the three sources: sampling, distribution shift and contamination. Then, the largest of the three rate
terms controls their sum up to a universal constant.
All constructions use the same binary decision problem so we first present this and provide some derivations which will be repeatedly used throughout the three lemmas.

\subsubsection{Tools required for the proof of Theorem \ref{thm:minimax}} \label{app:sec:setting}
Fix $B,K>0$ and bandwidth $\sigma >0$. Throughout this section of the appendix, let
\[
\mathcal X=\mathbb{R}^{d_{\cX}}, \quad \mathcal Z=\{-1,+1\},\qquad
k(x,x')=K \exp \left(-\frac{\|x-x^\prime\|^2_2}{2\sigma^2}\right) = K k_\sigma(x,x^\prime).
\]
Fix $a = 0$ and $b = (\sigma \sqrt{2\log 2},0,\dots,0) \in \bR^{d_{\cX}}$ so that $k(a,b) = K/2$, and note $k(a,a) = k(b,b) = K$. Define
\begin{align*}
    f(+1,x) = \frac{B}{\sqrt{K}}k(b,x), \quad f(-1,x) = \frac{B}{\sqrt{K}}k(a,x).
\end{align*}
The kernel is positive definite, bounded by $K$, and characteristic.
The loss is nonnegative and 
\begin{align*}
    \|f(1,\cdot)\|_k^2 = \frac{B^2}{K}k(b,b) = B^2, \quad \| f(-1,\cdot)\|_k^2 = \frac{B^2}{K}k(a,a) = B^2. 
\end{align*}
This construction thus satisfies the kernel and loss assumptions of Theorem \ref{thm:minimax}.

We will repeatedly use the two-point distribution supported on $\{a,b\}$, and define $\nu_p:=(1-p)\delta_{b}+p\delta_{a}$ with parameter $p\in[0,1]$. A direct calculation gives
\begin{align}
\cR(z;\nu_p)&=B\sqrt K \left(\frac{3}{4}-\frac{z(2p-1)}{4}\right).
\label{eq:D-risk}
\end{align}

In particular, for $\alpha\in(0,1/2]$, the distributions
$P_1=\nu_{1/2+\alpha}$ and $P_2=\nu_{1/2-\alpha}$ have respective
optimal decisions $z_1^\star=+1$ and $z_2^\star=-1$, and
\begin{equation}
\cR(z;P_j) - \cR(z^\star_j;P_j)=\alpha B\sqrt K\,
\mathbf 1\{z\ne z_j^\star\},\qquad j=1,2, \quad z\in\cZ.
\label{eq:D-gap}
\end{equation}
Moreover, we have that for the two-point distributions $\nu_p, \nu_q$:
\begin{align} 
   \MMD_k\left(\nu_p,\nu_q\right) 
    &= \left\| (1-p)k(b,\cdot) + pk(a,\cdot) - (1-q)k(b,\cdot)-qk(a,\cdot) \right\|_{k} \nonumber\\
    &= |q-p| \left\|k(a,\cdot)-k(b,\cdot) \right\|_{k}\nonumber\\
    &= |q-p| \sqrt{k(a,a)-2k(a,b) + k(b,b)} \nonumber\\
    &= |q-p| \sqrt{K}.\label{eq:mmd-ber}
\end{align}
Let $n\ge1$, $\epsilon\in[0,1/2]$, and $\rho_S\ge0$, and set
$m:=\lfloor\epsilon n\rfloor$. The Huber model class is
\[
\begin{aligned}
\mathcal M_k^{C1}(\epsilon,\rho_S):=
\bigl\{&(\train,\traincont,\test)
\in\mathcal P(\mathcal X)^3:\traincont=(1-\epsilon)\train+\epsilon F
\text{ for some }F\in\mathcal P(\mathcal X),\\
&\MMD_k(\train,\test)\le\rho_S \bigr\}.
\end{aligned}
\]
For C2, let
\[
\begin{aligned}
\mathcal A_m&:=\{A:\mathcal X^n\to\mathcal X^n:A \text{ is Borel measurable }, 
H(x,A(x))\le m\text{ for every }x\in\mathcal X^n\},\\
H(x,y)&:=\sum_{i=1}^n\mathbf 1\{x_i\ne y_i\},
\end{aligned}
\]
and define
\[
\begin{aligned}
\mathcal M_{k,n}^{C2}(\epsilon,\rho_S):=
\bigl\{&(\train,\test,A)
\in\mathcal P(\mathcal X)^2\times\mathcal A_m:
\MMD_k(\train,\test)\le\rho_S
\bigr\}.
\end{aligned}
\]

Equip $\cX = \bR^{d_{\cX}}$ with its Borel $\sigma-$algebra and $\cZ$ with the discrete $\sigma-$algebra. All probability measures are Borel probability measures, and all decision rules are measurable Markov kernels.
We abbreviate these classes as $\mathcal M^C(\epsilon,\rho_S)$
when $C\in\{C1,C2\}$ specifies the model. 
For an instance $\mathcal I\in\mathcal M^{C}(\epsilon,\rho_S)$, let $\mathbb P$ denote the law of the entire observed sample $\tilde{x}_{1:n}$. Under $\mathcal I\in\mathcal M^{C1}(\epsilon,\rho_S)$, $\bP=(\traincont)^{\otimes n}$. Under
$\mathcal I\in\mathcal M^{C2}(\epsilon,\rho_S)$, $\mathbb P$ is the distribution of $\tilde{x}_{1:n}=A(x_{1:n})$ when $x_{1:n}\sim(\train)^{\otimes n}$. Note here we are not talking about the empirical measure $\traincontn$ of specific observations but about the law of the full observed sample.

For $t\ge0$, the minimax tail probability is then:
\begin{equation}
\inf_{\widehat z}\sup_{\mathcal I\in\mathcal M^C(\epsilon,\rho_S)}
\text{Pr}_{\mathcal I}\!\left(
\cR(\hat{z}(\tilde{x}_{1:n});\test) - \cR(z^\star;\test)\ge t\right).
\label{eq:D-tail}
\end{equation}
The infimum is over all Markov kernels, $\hat{z}: \cX^n \rightsquigarrow \cZ$, representing possibly randomised decision rules, based on the full observed sample.

Throughout, for each instance $\mathcal I$, $\mathbb E_{\mathcal I}$ and $\Pr_{\mathcal I}$ refer to the observed sample randomness specified by $\mathcal I$ and include any independent randomness of $\hat{z}$. We use Le Cam's two-point method in expected-risk form which says that if two instances $\mathcal{I}_1$ and $\mathcal{I}_2$ have observation laws $\bP_1,\bP_2$, test distributions $\test_1,\test_2$, opposite optimal decisions, and a common excess risk cost under the wrong decision equal to $g > 0$, then every $\hat{z}$ satisfies \citep[see][Lemma 15.9]{Wainwright_2019}: 
\begin{equation}
\max_{j=1,2}\mathbb E_{\mathcal{I}_j}
\left[\cR(\hat{z}(\tilde{x}_{1:n});\test_j) - \cR(z^\star_j;\test_j)\right]
\ge\frac g4\left(1-\operatorname{TV}(\bP_1, \bP_2)\right).
\label{eq:D-lecam-expected}
\end{equation}
In all our two-point constructions, excess risk takes exactly the values zero and $g$. Hence, for each $j$ and every $\hat{z}$,
\begin{equation}
\mathbb E_{\mathcal{I}_j}
\left[\cR(\hat{z}(\tilde{x}_{1:n});\test_j) - \cR(z^\star_j;\test_j)\right]
=g\text{Pr}_{\mathcal{I}_j}\left(\cR(\hat{z}(\tilde{x}_{1:n});\test_j) - \cR(z^\star_j;\test_j)\ge g\right).
\label{eq:D-expectation-probability}
\end{equation}
Hence, in all the Lemmas that follow, we use a lower bound of the form in (\ref{eq:D-lecam-expected}) to obtain the required probability bound of the form in (\ref{eq:D-expectation-probability}).

\subsubsection{Individual lower bounds}
We now provide the three Lemmas based on the construction of Section \ref{app:sec:setting}.
\begin{lemma}[Sampling lower bound] \label{lem:sample}
   For the fixed decision problem and model classes of Section \ref{app:sec:setting}, $n \geq 1$, $\epsilon \in [0,0.5]$, $\rho_S \geq 0$ and $C \in \{C1,C2\}$ 
   \begin{align*}
       \inf_{\widehat z}\sup_{\mathcal I\in\mathcal M^C(\epsilon,\rho_S)}
\text{Pr}_{\mathcal I}\!\left(
\cR(\hat{z}(\tilde{x}_{1:n});\test) - \cR(z^\star;\test)\ge \frac{B}{8} \sqrt{\frac{K}{n}}\right) \geq \frac{1}{8}.
   \end{align*}
\end{lemma}
\begin{proof}
We construct an example of $\mathcal{I}_1$ and $\mathcal{I}_2$ such that Le Cam's two-point method in (\ref{eq:D-lecam-expected}) can be applied. First, define $P_1 := \nu_{(1+\Delta)/2}$ and $P_2 :=  \nu_{(1-\Delta)/2}$ for some $0\leq \Delta \leq \frac{1}{2}$ and take $\train_j = \test_j = P_j$ for $j=1,2$. Moreover, under \ref{cont:huber} set $F_j = P_j$ so that $\traincont_j = P_j$ as well and under \ref{cont:adv} take $A_j$ to be the identity map so that the observed sample has law $\bP_j = P_j^{\otimes n}$ in both cases. Hence, under any $\epsilon,\rho_S$ we have that $\mathcal{I}_1, \mathcal{I}_2 \in \mathcal{M}^{C}(\epsilon,\rho_S)$ for each $C \in \{C1,C2\}$. We can now use Le Cam's method. 

First, note that the observation laws $P_j^{\otimes n}$ satisfy: 
\begin{align*}
\KL(P_1^{\otimes n},P_2^{\otimes n}) &= n\KL(P_1,P_2) \\
&=n\Delta\log\frac{1+\Delta}{1-\Delta}\\
&\le3n\Delta^2
\end{align*}
where the first equality follows from the chain rule for the KL divergence, the second equality follows from the closed-form expression of the KL divergence for two Bernoulli distributions and the last inequality follows by using the fact that for any $\Delta \in [0,0.5]$ we have $\log(1+\Delta) \leq \Delta$ and $-\log(1-\Delta) \leq 2\Delta$. By Pinsker's inequality \citep[see][Lemma 2.5]{tsybakov2009introduction} it follows that:
\begin{align*}
    \TV(P_1^{\otimes n},P_2^{\otimes n}) \leq \sqrt{\frac{1}{2}\KL(P_1^{\otimes n},P_2^{\otimes n})} \leq \sqrt{\frac{3}{2}n\Delta^2}.
\end{align*}
Now to obtain the excess risk cost $g$ of choosing the wrong decision notice that by \eqref{eq:D-risk} and \eqref{eq:D-gap} we obtain for $i \neq j$:
\begin{align*}
    g := \cR(z^\star_j; P_i) - \cR(z^\star_i; P_i)= \frac{\Delta B \sqrt{K}}{2}.
\end{align*}
Hence, choosing $\Delta = \frac{1}{4\sqrt{n}}$ and using \eqref{eq:D-lecam-expected} we obtain
\[
\max_{j=1,2}\mathbb E_{\mathcal{I}_j}[\cR(\hat{z}(\tilde{x}_{1:n});P_j) - \cR(z^\star_j;P_j)]
\ge\frac g4\left(1-\sqrt{\frac3{32}}\right)
=\frac{B}{32}\sqrt{\frac Kn}\left(1-\sqrt{\frac3{32}}\right).
\]
Using
\eqref{eq:D-expectation-probability} (divided by $g$) in the second inequality, we obtain 
\begin{align*}
&\sup_{\mathcal{I} \in \mathcal{M}^C(\epsilon,\rho_S)} \text{Pr}_{\mathcal{I}}\left(\cR(\hat{z}(\tilde{x}_{1:n});\test) - \cR(z^\star;\test) \quad \geq \frac{B}{8} \sqrt{\frac{K}{n}} \right) \\
&\geq
\max_{j=1,2}\text{Pr}_{\mathcal{I}_j}\left(\cR(\hat{z}(\tilde{x}_{1:n});P_j) - \cR(z^\star_j;P_j)\ge \frac{B}{8} \sqrt{\frac{K}{n}}\right)\\
&
\ge\frac14\left(1-\sqrt{\frac3{32}}\right)\\
&\ge\frac18.
\end{align*}
Therefore, taking infimum yields
\begin{align*}
    \inf_{\hat{z}} \sup_{\mathcal{I} \in \mathcal{M}^C(\epsilon,\rho_S)} \text{Pr}_{\mathcal{I}}\left(\cR(\hat{z}(\tilde{x}_{1:n});\test) - \cR(z^\star;\test) \quad \geq \frac{B}{8} \sqrt{\frac{K}{n}} \right)\ge\frac18.
\end{align*}

\end{proof}

\begin{lemma}[Shift lower bound] \label{lem:shift}
   For the fixed decision problem and model classes of Section \ref{app:sec:setting}, $n \geq 1$, $\epsilon \in [0,0.5]$, $\rho_S \geq 0$ and $C \in \{C1,C2\}$ 
   \begin{align*}
   \inf_{\hat{z}} \sup_{\mathcal{I} \in \mathcal{M}^C(\epsilon,\rho_S)} \text{Pr}_{\mathcal{I}}\left(\cR(\hat{z}(\tilde{x}_{1:n});\test) - \cR(z^\star;\test) \quad \geq \frac{B}{2} \min\{\rho_S,\sqrt{K}\} \right)\ge\frac14.
   \end{align*}
\end{lemma}
\begin{proof}
When $\rho_S=0$, the threshold is zero and the claim follows
from nonnegativity of excess risk. Assume $\rho_S>0$ and set $\alpha:=\min\left\{\frac{\rho_S}{\sqrt{K}},\frac12\right\}$.
Set again the train distribution in both cases to be $\train:=\nu_{1/2}$, and test distributions $\test_1 = P_1 :=\nu_{1/2+\alpha}$ and $\test_2= P_2 := \nu_{1/2-\alpha}$. By (\ref{eq:mmd-ber}) we hence have $\MMD_k(\train,P_j^{\rm test}) =\alpha\sqrt{K}\le\rho_S$ for $j=1,2$. Finally, under \ref{cont:huber} choose $F_j=\train$ and under \ref{cont:adv} use the identity adversary.
Both observation laws then equal $\bP_j = (\train)^{\otimes n}$, so their total variation distance is zero. By \eqref{eq:D-gap}, the wrong-decision excess risk for $j\neq i$ is 
\begin{align*}
g:= \cR(z^\star_j; P_i) - \cR(z^\star_i; P_i)  = \alpha B\sqrt K
=B\min\{\,\rho_S,\frac{\sqrt K}{2}\}
\ge \frac{B}{2}\min\{\rho_S,\sqrt K\}.
\end{align*}
By \eqref{eq:D-lecam-expected}, every $\hat{z}$ satisfies
\[
\max_{j=1,2}\mathbb E_{\mathcal{I}_j}
[\cR(\hat{z}(\tilde{x}_{1:n});P_j) - \cR(z^\star_j;P_j)]
\ge\frac g4
\ge\frac B8\min\{\rho_S,\sqrt K\}.
\]
Dividing by $g$ and using (\ref{eq:D-expectation-probability}), we obtain
\begin{align*}
&\sup_{\mathcal{I} \in \mathcal{M}^C(\epsilon,\rho_S)} \text{Pr}_{\mathcal{I}}\left(\cR(\hat{z}(\tilde{x}_{1:n});\test) - \cR(z^\star;\test) \quad \geq \frac{B}{2}\min\{\rho_S,\sqrt{K}\} \right) \\
&\geq
\max_{j=1,2}\text{Pr}_{\mathcal{I}_j}(\cR(\hat{z}(\tilde{x}_{1:n});P_j) - \cR(z^\star_j;P_j)\ge \frac{B}{2} \min\{\rho_S,\sqrt{K}\})\\
&\ge\frac14.
\end{align*}
Therefore, taking infimum yields
\begin{align*}
    \inf_{\hat{z}} \sup_{\mathcal{I} \in \mathcal{M}^C(\epsilon,\rho_S)} \text{Pr}_{\mathcal{I}}\left(\cR(\hat{z}(\tilde{x}_{1:n});\test) - \cR(z^\star;\test) \quad \geq \frac{B}{2} \min\{\rho_S,\sqrt{K}\} \right)\ge\frac14.
\end{align*}

\end{proof}

\begin{lemma}[Contamination lower bound] \label{lem:cont}
    For the fixed decision problem and model classes of Section \ref{app:sec:setting}, $n \geq 1$, $\epsilon \in [0,0.5]$ and $\rho_S \geq 0$: 
   \begin{align*}
& \inf_{\hat{z}} \sup_{\mathcal{I} \in \mathcal{M}^{C1}(\epsilon,\rho_S)} \text{Pr}_{\mathcal{I}}\left(\cR(\hat{z}(\tilde{x}_{1:n});\test) - \cR(z^\star;\test) \quad \geq \frac{B}{2} \epsilon \sqrt{K}\right)\ge\frac14, \quad \text{and} \quad \\
  &\inf_{\hat{z}}\sup_{\mathcal{I} \in \mathcal{M}^{C2}(\epsilon,\rho_S)} \text{Pr}_{\mathcal{I}}\left(\cR(\hat{z}(\tilde{x}_{1:n});\test) - \cR(z^\star;\test) \quad \geq \frac{B}{16} \epsilon\sqrt{K}\right) \geq \frac18.
   \end{align*}
\end{lemma}

\begin{proof}
If $\epsilon=0$, both thresholds are zero, so nonnegativity of
excess risk proves the claims. Suppose $\epsilon>0$. For all contamination constructions below, set $P_j^{\rm test}=P_j^{\rm train}:=P_j$, $j=1,2$, so the shift constraint is satisfied for every $\rho_S$.

We first consider the Huber contamination case (\ref{cont:huber}). Consider two training distributions $P_1 := \nu_{1/2 + \alpha}$ and $P_2 := \nu_{1/2 - \alpha}$, for some $\alpha \in [0,0.5]$, and the associated contaminated distributions $\traincont_1 := (1-\epsilon) P_1 + \epsilon F_1$ and $\traincont_2 := (1-\epsilon) P_2 + \epsilon F_2$ for $F_1 := \delta_{b}$ and $F_2 := \delta_a$. 
Then we can choose $\alpha$ such that the contaminated training distributions $\traincont_1$ and $\traincont_2$ are indistinguishable even though $P_1 \neq P_2$. In particular, 
\begin{align*}
    \traincont_1(\{a\}) = (1-\epsilon)(0.5+\alpha), \quad \traincont_2(\{a\}) = (1-\epsilon)(0.5-\alpha) + \epsilon
\end{align*}
and setting them equal to each other we obtain $\alpha = \frac{\epsilon}{2(1-\epsilon)}$.  We hence have that for this example, the excess risk of choosing the wrong decision under each distribution is, for $j\neq i$:
\begin{align} \label{eq:excess-risk-cont}
    g = \cR(z_j^\star;P_i) - \cR(z_i^\star; P_i)  = B\sqrt{K} \alpha =  \frac{B\sqrt{K} \epsilon}{2(1-\epsilon)}.
\end{align}
By the choice of $\alpha$ we have $\traincont_1 = \traincont_2$ and hence, $\TV((\traincont_1)^{\otimes n},(\traincont_2)^{\otimes n}) = 0$. Therefore, by (\ref{eq:D-lecam-expected}) every $\hat{z}$ satisfies
\begin{align*}
    &\max_{j=1,2} \bE_{\mathcal{I}_j}[\cR(\hat{z}(\tilde{x}_{1:n}); P_j) - \cR(z^\star_j;P_j)]\geq \frac{1}{4}\frac{B\sqrt{K} \epsilon}{2(1-\epsilon)} (1 - \TV((\traincont_1)^{\otimes n},(\traincont_2)^{\otimes n})) =\frac{1}{8}\frac{B\sqrt{K} \epsilon}{1-\epsilon}.
    \end{align*}
Dividing by $g$ and using (\ref{eq:D-expectation-probability}), we obtain 
\begin{align*}
&\sup_{\mathcal{I} \in \mathcal{M}^{C1}(\epsilon,\rho_S)} \text{Pr}_{\mathcal{I}}\left(\cR(\hat{z}(\tilde{x}_{1:n});\test) - \cR(z^\star;\test) \quad \geq B\epsilon\sqrt{K}\frac{1}{2} \right) \\
&\quad \geq
\max_{j=1,2}\text{Pr}_{\mathcal{I}_j}\;\left(\cR(\hat{z}(\tilde{x}_{1:n});P_j) - \cR(z^\star_j;P_j)\ge  B\epsilon\sqrt{K}\frac{1}{2}\right)\\
&\quad \geq
\max_{j=1,2}\text{Pr}_{\mathcal{I}_j}\left(\cR(\hat{z}(\tilde{x}_{1:n});P_j) - \cR(z^\star_j;P_j)\ge   \frac{B\sqrt{K}\epsilon}{2(1-\epsilon)}\right)\\
&\quad = \frac{1}{g} \max_{j=1,2} \bE_{\mathcal{I}_j}[\cR(\hat{z}(\tilde{x}_{1:n}); P_j) - \cR(z^\star_j;P_j)]
\\
&\quad \ge\frac14.
\end{align*}
Therefore, taking the infimum yields
\begin{align*}
    \inf_{\hat{z}} \sup_{\mathcal{I} \in \mathcal{M}^{C1}(\epsilon,\rho_S)} \text{Pr}_{\mathcal{I}}\left(\cR(\hat{z}(\tilde{x}_{1:n});\test) - \cR(z^\star;\test) \quad \geq \frac{B}{2} \epsilon \sqrt{K}\right)\ge\frac14.
\end{align*}

We now consider the adversarial contamination case (\ref{cont:adv}). Suppose we have the same train and test distributions $\train_1 = \test_1 = P_1 := \nu_{1/2 + \alpha}$ and $\train_2 = \test_2 = P_2 := \nu_{1/2 - \alpha}$ as in the Huber case with some $\alpha \in [0,0.5]$. 
Hence, by (\ref{eq:D-gap}), we again have that the excess risk of choosing the wrong decision under each of the two distributions is $B\sqrt{K}\alpha$. 
It remains to define the contaminated distributions in a way that will allow us to choose $\alpha$ such that $\TV(\bP_1,\bP_2)$ is bounded.
In this case, there is no contamination distribution $F$, instead, the adversary defines some map $A:\cX^n \to \cX^n$ such that at most $m := \lfloor{\epsilon n}\rfloor$ points are replaced.

We first establish a lower bound proportional to $m/n$, which is trivial when $m=0$. For this construction, assume therefore that $m\geq 1$. We will later use Lemma \ref{lem:sample} to handle the small-budget regime. Set
$\alpha:=\frac{m}{4n}$. 
We first construct randomised admissible adversaries. Set $q:=\frac{\alpha}{1/2+\alpha}$, and let $U_1,\ldots,U_n$ be independent uniform random variables on $[0,1]$, independent of the clean sample. For $x\in\{a,b\}^n$ and $u\in[0,1]^n$, define
\[
M_1(x,u):=\{i:x_i=a,\ u_i\le q\},
\qquad
M_2(x,u):=\{i:x_i=b,\ u_i\le q\}.
\]
Let $S_j(x,u)$ contain the first
$\min\{m,|M_j(x,u)|\}$ indices of $M_j(x,u)$ in increasing order, let $\tau(a) = b, \tau(b) = a$
and define
\[
[A_j(x;u)]_i
:=
\begin{cases}
\tau(x_i), & i\in S_j(x,u),\\
x_i, & i\notin S_j(x,u).
\end{cases}
\]
For $x \notin \{a,b\}^n$ define $A_j(x;u) = x$. For every fixed $u$, this defines a Borel-measurable map on $\cX^n$ that changes at most $m$ coordinates.
For every $x$ and $u$, $H(x,A_j(x;u))\le m$.
Thus each adversary always contaminates at most $m$ points.

To analyse the corrupted observation laws, consider the uncapped maps $\overline A_j$, which flip every coordinate in $M_j(x,u)$. For $x\notin\{a,b\}^n$, set $\overline A_j(x;u)=x$.
Under $P_1^{\otimes n}$, each coordinate of $\overline A_1(x_{1:n};U)$ satisfies
\[
\Pr\bigl([\overline A_1(x_{1:n};U)]_i=a\bigr)
=
\left(\frac12+\alpha\right)(1-q)
=
\frac12.
\]
Similarly, under $P_2^{\otimes n}$,
\[
\Pr\bigl([\overline A_2(x_{1:n};U)]_i=a\bigr)
=
\frac12-\alpha+
\left(\frac12+\alpha\right)q
=
\frac12.
\]
Since the clean observations and auxiliary uniforms are independent
across coordinates, both uncapped output laws equal
\[
Q:=\left(\frac12\delta_{b}+\frac12\delta_{a}\right)^{\otimes n}.
\]

Under hypothesis $j$, the number of marked coordinates
$N_j:=|M_j(x_{1:n},U)|$ has distribution
\[
N_j\sim\operatorname{Bin}(n,\alpha),
\qquad
\mathbb E_j[N_j]=n\alpha=\frac m4.
\]
The capped and uncapped outputs coincide whenever $N_j\le m$.
Consequently, since $\bP_j$ denotes the law of $A_j(x_{1:n};U)$ under $x_{1:n}\sim P_j^{\otimes n}$, the coupling inequality and Markov's inequality give
\[
\TV(\bP_j,Q) \le \text{Pr}_{x_{1:n}\sim P_j^{\otimes n}, U}(N_j>m) \le \frac{\mathbb E_{x_{1:n}\sim P_j^{\otimes n}, U}[N_j]}{m} = \frac14.
\]
By the triangle inequality, $\TV(\bP_1,\bP_2)\le \frac12.$
Fix any decision rule $\hat{z}$ taking values in $\{-1,+1\}$. Let $e_1:=\text{Pr}_{\tilde{x}_{1:n}\sim\bP_1}(\hat{z}(\tilde{x}_{1:n})=-1)$ and $e_2:=\text{Pr}_{\tilde{x}_{1:n}\sim\bP_2}(\hat{z}(\tilde{x}_{1:n})=+1)$.
Then 
\[
e_1+e_2\ge1-\TV(\bP_1,\bP_2) \ge \frac12.
\]
It hence follows that 
\begin{align}
\max_{j=1,2}
\bE_{U}\mathbb E_{x_{1:n}\sim P_j^{\otimes n}}\left[
\cR(\hat{z}(A_j(x_{1:n};U));P_j) -\cR(z_j^\star;P_j)
\right]
&=
B\sqrt K\,\alpha\,\max\{e_1,e_2\}\nonumber\\
&\ge \frac12
B\sqrt K\,\alpha\,(e_1+e_2)\nonumber\\
&\ge
\frac14 B\sqrt K\,\alpha = \frac{g}{4} =
\frac{1}{16} B\sqrt K\,\frac mn.\label{eq:gb}
\end{align}

It remains to pass to deterministic adversaries. Recall that $\mathcal A_m$
is the class of Borel-measurable maps satisfying
$H(x,A(x))\le m$ for every input $x$. For every fixed
$u\in[0,1]^n$, the map $A_j(\cdot;u)$ belongs to $\mathcal A_m$.
Therefore, for each $j$ and fixed $\hat{z}$,
\[
\begin{aligned}
&\sup_{A\in\mathcal A_m}
\mathbb E_{x_{1:n}\sim P_j^{\otimes n}}\left[
\cR(\widehat z(A(x_{1:n}));P_j)-\cR(z_j^\star;P_j)
\right]\\
&\qquad\ge
\mathbb E_U\mathbb E_{x_{1:n}\sim P_j^{\otimes n}}\left[
\cR(\widehat z(A_j(x_{1:n};U));P_j)-\cR(z_j^\star;P_j)
\right].
\end{aligned}
\]
Hence the same lower bound holds for the worst-case expected excess risk over deterministic adversaries.
Therefore, combining this with (\ref{eq:gb}) and (\ref{eq:D-expectation-probability}) we have:
\begin{align*}
    &\sup_{\mathcal{I} \in \mathcal{M}^{C2}(\epsilon,\rho_S)} \text{Pr}_{\mathcal{I}}\left(\cR(\hat{z}(\tilde{x}_{1:n});\test) - \cR(z^\star;\test) \quad \geq \frac{B}{4}\sqrt{K} \frac{m}{n}\right) \\
    &\geq \max_{j=1,2}\sup_{A\in\mathcal A_m}
\text{Pr}_{x_{1:n}\sim P_j^{\otimes n}}\left(
\cR(\widehat z(A(x_{1:n}));P_j)-\cR(z_j^\star;P_j)\geq \frac{B}{4}\sqrt{K} \frac{m}{n}
\right) \\
&= \frac{1}{g} \max_{j=1,2} \sup_{A \in \cA_m} \bE_{x_{1:n}\sim P_j^{\otimes n}}[\cR(\widehat z(A(x_{1:n}));P_j)-\cR(z_j^\star;P_j)]\\
&\geq \frac14.
\end{align*}

Now if $\epsilon n \geq 2$, we have $m:=\lfloor{\epsilon n\rfloor} \geq \frac{\epsilon n}{2}$ and hence 
\begin{align*}
    \sup_{\mathcal{I} \in \mathcal{M}^{C2}(\epsilon,\rho_S)} \text{Pr}_{\mathcal{I}}\left(\cR(\hat{z}(\tilde{x}_{1:n});\test) - \cR(z^\star;\test) \quad \geq \frac{B}{8} \epsilon\sqrt{K}\right) \geq \frac14
\end{align*}
and it hence remains valid also at the smaller threshold $\frac{B}{16}\epsilon \sqrt{K}$.
In the case, $\epsilon n < 2$, we have $\epsilon < \frac{2}{n} \leq \frac{2}{\sqrt{n}}$ and hence $\frac{B}{16} \epsilon \sqrt{K} < \frac{B}{8} \sqrt{\frac{K}{n}}$. It then follows by Lemma \ref{lem:sample} that 
\begin{align*}
    \sup_{\mathcal{I} \in \mathcal{M}^{C2}(\epsilon,\rho_S)} \text{Pr}_{\mathcal{I}}\left(\cR(\hat{z}(\tilde{x}_{1:n});\test) - \cR(z^\star;\test) \quad \geq \frac{B}{16} \epsilon\sqrt{K}\right) \geq \frac18.
\end{align*}
Since the decision rule was arbitrary, taking the infimum over $\hat{z}$ completes the proof.
\end{proof}

\subsubsection{Proof of Theorem \ref{thm:minimax}}

\begin{proof}
  Fix $B,K>0$. 
  Choose $\mathcal X=\bR^{d_\cX}$, $\mathcal Z=\{-1,+1\}$, the Gaussian kernel $Kk_\sigma$, support points and loss defined as in Section \ref{app:sec:setting}. This choice is independent of $n,\epsilon,\rho_S$.
Fix $n\ge1$, $\epsilon\in[0,1/2]$, $\rho_S\ge0$, and
$C\in\{C1,C2\}$. Define
\[
t_1:=B\epsilon\sqrt K,\qquad
t_2:=B\min\{\rho_S,\sqrt K\},\qquad
t_3:=B\sqrt{\frac Kn}.
\]
Lemmas \ref{lem:sample}, \ref{lem:shift} and \ref{lem:cont} apply to this same kernel and loss. In particular, they imply that, for every $\hat{z}$,
\[
\sup_{\mathcal I\in\mathcal M^C(\epsilon,\rho_S)}
\text{Pr}_{\mathcal I}\left(
\cR(\hat{z}(\tilde{x}_{1:n});\test)
-\cR(z^\star;\test)
\ge \frac{t_i}{16}
\right)
\ge\frac1{8},
\qquad i=1,2,3.
\]
Choose $i_\star\in\arg\max_{i\in\{1,2,3\}}t_i$. Then $\frac{t_{i_\star}}{16}\ge\frac{t_1+t_2+t_3}{48}$ so for every $\hat{z}$,
\[
\begin{aligned}
&\sup_{\mathcal I\in\mathcal M^C(\epsilon,\rho_S)}
\text{Pr}_{\mathcal I}\left(
\cR(\widehat z(\widetilde x_{1:n});\test)
-\cR(z^\star;\test)
\ge\frac{t_1+t_2+t_3}{48}
\right)
\\
&\quad\ge
\sup_{\mathcal I\in\mathcal M^C(\epsilon,\rho_S)}
\text{Pr}_{\mathcal I}\left(
\cR(\widehat z(\widetilde x_{1:n});\test)
-\cR(z^\star;\test)
\ge\frac{t_{i_\star}}{16}
\right)
\\
&\quad\ge\frac1{8}.
\end{aligned}
\]
Taking the infimum over all decision rules yields
\[
\inf_{\widehat z}
\sup_{\mathcal I\in\mathcal M^C(\epsilon,\rho_S)}
\text{Pr}_{\mathcal I}\left(
\cR(\hat{z}(\tilde{x}_{1:n});\test)
-\cR(z^\star;\test)
\ge
\frac B{48}\left[
\epsilon\sqrt K+\min\{\rho_S,\sqrt K\}
+\sqrt{\frac Kn}
\right]
\right)
\ge\frac18.
\]
Thus the theorem holds under both contamination models with
the universal constant $c=1/48$.
\end{proof}

\subsection{MMD-DRO versus ERM beyond the minimax rate} \label{app:erm-example}
As discussed in Remark \ref{rem:erm-minimax}, under the uniform condition $\sup_{z \in \cZ}\|f(z,\cdot)\|_k \leq B$, unregularised ERM on the contaminated sample attains the same worst-case rate as MMD-DRO, so the lower bound alone does not establish an advantage of MMD-DRO. The distinction is that Theorem \ref{thm:general} depends only on $\|f(z^\star,\cdot)\|_k$, which can be much smaller than $B$. We now provide an illustrative example.

Fix $\epsilon \in (0,0.5)$ and let $k$ be the RBF kernel $k_\sigma$ on $\cX = \bR^{d_\cX}$, so that Assumption \ref{as:kernel} holds with $K=1$ and $k$ is pointwise nonnegative. Choose $a,b \in \cX$ with $k(a,b) = \epsilon/8$, i.e. $\|a-b\|_2 = \sigma\sqrt{2\log(8/\epsilon)}$. Let
\begin{align*}
    \train = \test = \left(1-\frac{\epsilon}{2}\right)\delta_a + \frac{\epsilon}{2}\delta_b, \qquad \cZ = \{s,r\}, \qquad f(s,x) = k(a,x), \qquad f(r,x) = \frac{4}{\epsilon}k(b,x).
\end{align*}
Both losses lie in $\cH_k$, with $\|f(s,\cdot)\|_k = \sqrt{k(a,a)} = 1$ and $\|f(r,\cdot)\|_k = 4/\epsilon > 1$.
The safe decision $s$ has test risk
\begin{align*}
    \cR(s;\test) = \left(1-\frac{\epsilon}{2}\right) + \frac{\epsilon}{2}\cdot\frac{\epsilon}{8} = 1 - \frac{\epsilon}{2} + \frac{\epsilon^2}{16} < 1,
\end{align*}
whereas the risky decision $r$ has test risk
\begin{align*}
    \cR(r;\test) = \left(1-\frac{\epsilon}{2}\right)\frac{4}{\epsilon}\cdot\frac{\epsilon}{8} + \frac{\epsilon}{2}\cdot\frac{4}{\epsilon} = \frac{5}{2} - \frac{\epsilon}{4} > 2.
\end{align*}
Thus $z^\star = s$, $\|f(z^\star,\cdot)\|_k = 1$, and choosing $r$ incurs excess risk $\frac{3}{2} + \frac{\epsilon}{4} - \frac{\epsilon^2}{16} > \frac{3}{2}$.

Under \ref{cont:adv}, the adversary can replace up to $\lfloor \epsilon n\rfloor$ observations. Let $N_b$ denote the number of clean observations equal to $b$, so that $N_b \sim \text{Bin}(n,\epsilon/2)$. Since $N_b/n \to \epsilon/2 < \epsilon$ almost surely, the event $E_n := \{N_b \leq \lfloor\epsilon n\rfloor\}$ satisfies $\Pr(E_n) \to 1$ as $n \to \infty$ for fixed $\epsilon > 0$. On $E_n$, the adversary can replace every occurrence of $b$ by $a$, yielding $\traincontn = \delta_a$. The empirical risks are then $\cR(s;\delta_a) = k(a,a) = 1$ and $\cR(r;\delta_a) = \frac{4}{\epsilon}k(a,b) = \frac12$, so ERM selects $r$ and incurs excess risk greater than $3/2$. This is consistent with the worst-case ERM bound $2B\,\MMD_k(\traincontn,\test)$, which here involves $B = 4/\epsilon$.

For MMD-DRO, on $E_n$, we have
\begin{align*}
    \MMD_k(\delta_a,\test) = \frac{\epsilon}{2}\|k(a,\cdot)-k(b,\cdot)\|_k = \frac{\epsilon}{2}\sqrt{2 - \frac{\epsilon}{4}} \leq \frac{\epsilon}{\sqrt{2}}.
\end{align*}
The radius $\rho(\delta,n)$ of Theorem \ref{thm:general} with $\rho_C = \epsilon\sqrt{2}$ (Proposition \ref{prop:huber-adv} with pointwise nonnegative kernel) and $\rho_S = 0$ therefore satisfies $\rho(\delta,n) > \epsilon/\sqrt2$, so $\test \in \cB_{\rho,k}(\delta_a)$. Since $0 \leq k \leq 1$, the robust risk of $s$ is $\sup_{Q \in \cB_{\rho,k}(\delta_a)}\bE_{X\sim Q}[k(a,X)] = 1$, attained at $Q = \delta_a$, whereas the robust risk of $r$ is at least $\cR(r;\test) > 2$ since $\test$ is feasible. Hence MMD-DRO selects $s = z^\star$ and incurs zero excess risk on $E_n$.

In this example, the uniform RKHS norm bound $B = 4/\epsilon$ is much larger than the norm of the test-optimal loss, $\|f(z^\star,\cdot)\|_k = 1$. ERM yields a suboptimal decision due to the contamination, even though its worst-case bound holds, whereas MMD-DRO yields the optimal decision in line with Theorem \ref{thm:general}.

\section{Additional experimental details} \label{app:exps}
In this section we provide additional experimental details and results. In particular, Appendix \ref{app:sec:A} contains details about the experimental setup of Section \ref{sec:expA} and Appendix \ref{app:sec:expB} contains experimental details about the regression experiment of Section \ref{sec:expB} as well as additional experimental results.
All experiments were run locally on a MacBook Pro with an Apple M4 Pro processor (14 CPU cores: 10 performance and 4 efficiency), 24 GB of unified memory, and macOS 15.6.1. Computations used the CPU, no GPU acceleration, internal cluster, or cloud infrastructure was used. 
\subsection{Additional details for the experiment of Section \ref{sec:expA}} \label{app:sec:A}
\subsubsection{Closed form expressions}
\label{app:closed-forms}

Recall the setup of Section \ref{sec:expA}: $\cX = [-1,1]$, the RBF kernel $k_\sigma$ with $\sigma = 0.2$, design points
$u_{1:4} = (-0.75,-0.25,0.25,0.75)$, decision space the simplex $\cZ = \Delta^4$, and loss $f(z,x) = \sum_{j=1}^{4} z_j^2 k_\sigma(u_j,x)$. Write $\mu^j_{\test} := \bE_{X\sim\test}[k_\sigma(u_j,X)]$, so that $\cR(z;\test) = \sum_j z_j^2 \mu^j_{\test}$, and note $\mu^j_{\test} > 0$ since $k_\sigma > 0$.

\paragraph{Optimal decision and risk} Minimising $\sum_j z_j^2\mu^j_{\test}$ subject to $\sum_j z_j = 1$ and $z \geq 0$, the Lagrangian $\sum_j z_j^2\mu^j_{\test} - \lambda(\sum_j z_j - 1)$ has stationarity condition $2z_j\mu^j_{\test} = \lambda$ for each $j$, so $z_j \propto 1/\mu^j_{\test}$. The objective is strictly convex and the constraint set is convex, so this stationary point is the unique minimiser, and it satisfies $z_j > 0$ automatically. Normalising with $S(\test) := \sum_l 1/\mu^l_{\test}$ gives
\begin{align*}
  z^\star_j = \frac{1}{\mu^j_{\test} S(\test)},
  \qquad
  \cR(z^\star;\test) = \sum_j \frac{\mu^j_{\test}}{(\mu^j_{\test}S(\test))^2}
  = \frac{1}{S(\test)} .
\end{align*}

\paragraph{RKHS norm} Since $f(z^\star,\cdot) = \sum_j \alpha_j k_\sigma(u_j,\cdot)$
with $\alpha_j = (z^\star_j)^2$, the reproducing property gives
$\|f(z^\star,\cdot)\|_{k}^2 = \sum_{j,l}\alpha_j\alpha_l k_\sigma(u_j,u_l)
= \alpha^\top K_{UU}\alpha$, where $(K_{UU})_{jl} = k_\sigma(u_j,u_l)$. This
also confirms Assumption~\ref{as:rkhs}, as $f(z,\cdot)$ is a finite kernel expansion for every $z \in \Delta^4$.

\paragraph{Computing $\mu^j_{\test}$} All distributions below are supported on $\cX = [-1,1]$, so each $\mu^j_{\test}$ is evaluated by Gauss-Legendre quadrature on a grid of 4,000 points.

\subsubsection{Distributions and settings definitions}

\paragraph{Contamination.} Under \ref{cont:huber}, each observation is independently replaced with probability $\epsilon$ by a draw from $\operatorname{U}[0.8,1]$. Under \ref{cont:adv}, $\lfloor\epsilon n\rfloor$ points are chosen uniformly without replacement and replaced by a numerical maximiser of $f(z^\star,x)$ on $[-1,1]$. 

\paragraph{Distribution shifts.} We use the following three constructions.

\begin{enumerate}
\item \textbf{\ref{shift:geom}--MMD.} Let $G$ be $N(0.7,0.1^2)$ conditioned on $[-1,1]$, and set $P^{\mathrm{test}}=(1-t)P^{\mathrm{train}}+tG$, where $t=\rho_0/\operatorname{MMD}_k(P^{\mathrm{train}},G)$. Linearity of the kernel mean embedding gives $\operatorname{MMD}_k(P^{\mathrm{train}},P^{\mathrm{test}})=\rho_0$ when the denominator is evaluated exactly. The implementation evaluates it numerically and uses $\rho_S=\rho_0$.
\item \textbf{\ref{shift:geom}--Wasserstein.} Set $X^{\mathrm{test}}=X^{\mathrm{train}}+\Delta$, with $|\Delta|\leq0.15$ so that the translated support remains in $\mathcal X$. For every $p\geq1$, $W_p(P^{\mathrm{train}},P^{\mathrm{test}})=|\Delta|$ and Section \ref{app:rbf-constant} gives $\rho_S=|\Delta|/\sigma$.
\item \textbf{\ref{shift:density-band}.} For amplitude $a$, set $p^{\mathrm{test}}(x)\propto p^{\mathrm{train}}(x)(1+a\sin(\pi x))$. The density is normalised numerically, and $\gamma_0=\int_{-1}^1|p^{\mathrm{test}}(x)-p^{\mathrm{train}}(x)|\,dx$ is evaluated numerically. We use $\rho_S=\gamma_0\sqrt K=\gamma_0$.
\end{enumerate}

Since the RBF kernel is pointwise nonnegative, both contamination models use $\rho_C=\epsilon\sqrt{2K}=\sqrt2\epsilon$. At confidence level $\delta=0.05$, the total radius is
\[
\rho(\delta,n)=\sqrt2\epsilon+\rho_S+
\frac{1+\sqrt{2\log(1/\delta)}}{\sqrt n}.
\]

\paragraph{Discrepancy comparisons.} For \ref{cont:huber}, Proposition \ref{prop:huber-adv} bounds the MMD between $\train$ and $(1-\epsilon)\train+\epsilon F$. We compare this quantity with $\rho_C$. For \ref{cont:adv}, we compare $\MMD_k(\trainn,\traincontn)$ with $\rho_C$, using $n=500$ and reporting its mean over 500 independent replications. Shift comparisons use the population MMD between $\train$ and $\test$. The parameter grids for Figure \ref{fig:expA-tightness-cont}(a) are provided in Table \ref{tab:setting-discrepancy}.

\begin{table}
\caption{Parameter grids for the contamination and shift MMD comparisons in Figure \ref{fig:expA-tightness-cont}(a).}
\label{tab:setting-discrepancy}
\centering
\small
\begin{tabular}{lll}
\toprule
Construction & Varied parameter & Values \\
\midrule
\ref{cont:huber} and \ref{cont:adv}, no shift & $\epsilon$ & $0.02,0.05,0.10,0.15,0.20$ \\
\ref{shift:geom}--MMD, no contamination & $\rho_0$ & $0.05,0.10,0.15,0.20,0.25$ \\
\ref{shift:geom}--Wasserstein, no contamination & $\Delta$ & $0.02,0.05,0.08,0.11,0.14$ \\
\ref{shift:density-band}, no contamination & $a$ & $0.10,0.20,0.30,0.40,0.50$ \\
\bottomrule
\end{tabular}
\end{table}

\paragraph{Coverage.} At $n=500$, we check whether $\MMD_k(\test,\traincontn)\leq\rho(0.05,500)$ in each of the settings presented in Table \ref{tab:coverage}.
All eight settings satisfy this numerical inclusion check in all 500 replications. Each estimated coverage is therefore $1$, with a two-sided 95\% binomial confidence interval of $[0.99265,1]$, describing Monte Carlo sampling uncertainty.

\begin{table}
\caption{Contamination and shift settings used for the ambiguity-set coverage check at $n=500$ and $\delta=0.05$.}
\label{tab:coverage}
\centering
\small
\begin{tabular}{llll}
\toprule
Contamination & $\epsilon$ & Shift & Shift parameter \\
\midrule
None & $0$ & None & -- \\
C1 & $0.05$ & None & -- \\
None & $0$ & S1--Wasserstein & $\Delta=0.03$ \\
C1 & $0.05$ & S1--MMD & $\rho_0=0.02$ \\
C2 & $0.05$ & None & -- \\
C2 & $0.10$ & None & -- \\
C2 & $0.02$ & S2 & $a=0.10$ \\
C2 & $0.05$ & S1--Wasserstein & $\Delta=0.02$ \\
\bottomrule
\end{tabular}
\end{table}

\paragraph{Excess risk.} Figure \ref{fig:rate} is created with 500 replications and sample size $$n\in\{100,200,300,500,700,1000,1500,2000,3000,5000,10000\}.$$
Figure \ref{fig:expA-tightness-cont}(b) sets $n=10^4$, no shift, and $\epsilon\in\{0,0.05,0.10,0.15,0.20,0.25,0.30\}$ under each contamination model, again using 500 replications. We report the empirical 0.95-quantile, computed with NumPy's default linear interpolation. The comparison curves are $2B\rho(0.05,n)$, where $B := \|f(z^\star,\cdot)\|_k$, the coverage-event bound $2B\sqrt K$ from Remark \ref{rem:nonvacuous}, and, in Figure \ref{fig:rate}, the limiting value $2B(\rho_C+\rho_S)$. Replications are independent within a cell and random seeds are reused across cells to allow for comparison.

\subsubsection{Solving MMD-DRO for this problem}
Recall by (\ref{eq:mmd-dro-dual}) that the dual formulation of the MMD-DRO problem is:
\begin{align*}
    \min_{z\in\Delta^4,\;g_0\in\mathbb R,\;g\in\cH_k}
\left\{
g_0+\int g(x)\,d\traincontn(x)+\rho\|g\|_{k}
:\;
f(z,x)\leq g_0+g(x)\quad\forall x\in[-1,1]
\right\}.
\end{align*}
\cite{zhu2021kernel} (Equation 7) proceed by approximating the constraint set with a finite constraint set $\{\zeta_1, \dots, \zeta_M \} $ and solving the relaxed program:
\begin{align*}
    \min_{z\in\Delta^4,\;g_0\in\mathbb R,\;g\in\cH_k}
\left\{
g_0+\int g(x)\,d\traincontn(x)+\rho\|g\|_{k}
:\;
f(z,\zeta_j)\leq g_0+g(\zeta_j)\quad\forall j \in \{1,\dots,M\}
\right\}.
\end{align*}
To avoid heavily relying on a fixed set $\{\zeta_j\}_{j=1}^M$,  we approximate the semi-infinite program by adaptively enlarging the constraint set, following the general algorithm
of \cite{blankenship1976infinitely} (Section 2.1), by approximately separating violated constraints. In particular, at each iteration, the problem over the current finite constraint set is solved as a second-order cone program. We then approximately maximise  $f(z,x)- g_0-g(x)$ over $[-1,1]$ and add the point found if its violation exceeds the prescribed tolerance.

To do this, note that for a current constraint set $S$, the RKHS function is represented as
\[
g(\cdot)=\sum_{\zeta\in S}\beta_\zeta k(\zeta,\cdot)
       +\gamma\mu_{\traincontn}(\cdot),
\qquad
\mu_{\traincontn}(\cdot)
=\frac1n\sum_{i=1}^n k(\tilde{X}_i,\cdot).
\]
We initialise $S$ with $u_{1:4}$ and eight uniformly sampled
domain points. Each finite conic problem is solved with the MOSEK solver version 11.2.2 \citep{mosek}. Note that an academic license was obtained to use this solver. Constraint
separation uses multistart L-BFGS-B, initialised at $u_{1:4}$, the current constraint points, and 60 additional uniform points. The algorithm stops when the estimated maximum violation is at most $10^{-5}$, or after 25
exchange iterations. We impose the numerical safeguard $|g_0|\leq 10K$ and record whether it is active.

Note that here we follow the established KDRO \citep{zhu2021kernel} finite-constraint approach. However, this does not provide a continuous-domain feasibility certificate, and all figures evaluate numerical approximations. Across 34,500 numerical decisions, all exchange runs met the local separation stopping criterion within 18 iterations, none reached the iteration cap or activated the intercept safeguard. No returned conic solve was marked as `optimal inaccurate'. These diagnostics do not certify continuous-domain feasibility or an objective gap relative to the unrestricted MMD-DRO optimum and the figures of Section \ref{sec:expA} report the measured risks of the implemented numerical decisions according to existing methods of solving MMD-DRO in the literature.

\subsection{Additional details for regression experiment}\label{app:sec:expB}

\subsubsection{Setting and assumptions verification}
\paragraph{Data distributions}
Recall the setting of Section \ref{sec:expB}.
We take $d=5$, $n=100$, 30 independent training replications, uncertainty set $\mathcal X=[-1,1]^5\times[-3,3]$, and decision set $\mathcal Z=\{z\in\mathbb R^5:\|z\|_2\leq3\}$. To define $z_0$, we draw $v$ uniformly from $[-1,1]^5$ using NumPy's default random generator with seed 0 and set $z_0=1.2v/\|v\|_2$.
For $\train$, we have $\xi\sim\operatorname{Unif}([-0.8,0.8]^5)$ and $y=\xi^\top z_0+\eta$, with independent $\eta\sim N(0,0.4^2)$, and retain the whole pair only if $|y|\leq2.5$, where conditioning applies to the joint law.
Under \ref{cont:huber}, each observation $(\xi,y)$ is independently replaced with probability $\epsilon$ by $(\xi_C,y_C)$ distributed as:
\begin{align*}
\xi_C\sim\operatorname{U}([0.9,1]^5),
\qquad y_C=\xi_C^\top z_0-1+\eta,
\qquad\eta\sim N(0,0.4^2),
\end{align*}
conditioned on $|y_C|\leq3$. 
For $\test$, we draw $u\sim\operatorname{U}([-0.8,0.8]^5)$, set $\xi=u+0.1e_1$, generate $y=\xi^\top(0.4z_0)+\eta$, and condition the pair on $|y|\leq2.5$. 
\paragraph{Kernel definition and Assumption \ref{as:kernel}.} We consider the product of Matérn-$3/2$ kernels defined as:
\[
k((\xi,y),(\xi',y'))=
\left(1+\sqrt3 \frac{\|\xi-\xi^\prime\|_2}{\ell_\xi}\right)\exp
\left(-\sqrt3 \frac{\|\xi-\xi^\prime\|_2}{\ell_\xi}\right) \left(1+\sqrt3 \frac{|y-y^\prime|}{\ell_y}\right)\exp\left(-\sqrt3 \frac{|y-y^\prime|}{\ell_y}\right) 
\]
and take $\ell_\xi=0.5\sqrt5$ and $\ell_y=1.5$, i.e. half the distance from the centre of the domains ( $[-1,1]^5$ and $[-3,3]$ respectively), to each of their corners. 
These are held fixed across all settings and replications. Both factors have unit variance so Assumption \ref{as:kernel} is satisfied with $K=1$. Moreover, since each factor is pointwise nonnegative, $k$ is also pointwise nonnegative meaning that Proposition \ref{prop:huber-adv} holds with $\rho_C = \epsilon \sqrt{2}$.

\paragraph{Assumption \ref{as:rkhs}.} On the bounded covariate and response domains, the two Matérn RKHSs $\mathcal{H}_{k_{\Xi}}$ and $\mathcal{H}_{k_Y}$ are norm-equivalent to the Sobolev spaces $H^4([-1,1]^5)$ and $H^2([-3,3])$, respectively \citep[][Example 2.6]{kanagawa2018gaussian}. These Sobolev spaces contain all polynomials restricted to the corresponding domains, because the domains are bounded and the required derivatives are square-integrable. To verify that $f(z^\star,(\xi,y))$ belongs to $\mathcal{H}_k$, where $k := k_\Xi \otimes k_Y$, first note that expanding $f(z,(\xi,y))$ we get:
\[
f(z,(\xi,y)) = (y-\xi^\top z)^2
= y^2-2 y (\xi^\top z) + (\xi^\top z)^2.
\]
Each term is a product of a polynomial in $\xi$ belonging in $\mathcal{H}_{k_\Xi}$ and a polynomial in $y$ belonging in $\mathcal{H}_{k_Y}$ hence $\mathcal{H}_k$ contains these products and their finite sums. So this finite sum belongs to $\mathcal H_k$ for every $z\in\mathcal Z$ and Assumption \ref{as:rkhs} holds for $z^\star$. 

\paragraph{Excess risk metric.} For each $\test$ instance, we draw an independent sample of $10^5$ $(\xi,y)$ pairs and compute 
\begin{align*}
    \hat{z}^\star \in \arg\min_{\|z\|_2 \leq 3} \frac{1}{10^5} \sum_{i=1}^{10^5} (y_i - \xi_i^\top z)^2.
\end{align*}
A separate test sample $\{x_j^{\mathrm{test}}\}_{j=1}^{5000}$ is used to estimate the excess risk and is shared by all methods and training replications, i.e.
\[
\Delta\widehat{\cR}(\hat{z}; \test)
=\frac1{5000}\sum_{j=1}^{5000}
\{f(\hat{z},x_j^{\mathrm{test}})-f(\hat{z}^\star,x_j^{\mathrm{test}})\}.
\]
The oracle and test samples are held fixed across training replications so that the reported excess risk is a Monte Carlo estimate relative to a numerically estimated oracle. Plotted points are means over 30 replications and error bars are one sample standard deviation divided by $\sqrt{30}$.

\subsubsection{Cross-validation and inflated radii} \label{app:sec:cv}
For each contaminated training sample, we form three folds and consider $$\rho \in\{0,0.001,0.003,0.01,0.03,0.10,0.30\}.$$
For each candidate radius, a decision is fitted using the other two folds. Within a validation fold $V$, we discard the largest $\lfloor0.05|V|\rfloor$ squared losses and average the remainder.  For $n=100$, this removes one loss per fold. The selection score is the unweighted mean of the three fold scores. We choose its minimiser, breaking exact ties in favour of the smaller radius, and denote it by $\widehat\rho_{\mathrm{CV}}$. The trimming fraction is fixed across contamination levels. 
We compare bounded ERM with MMD-DRO refitted on all observations at radii
\[
\widehat\rho_{\mathrm{CV}},\quad
\widehat\rho_{\mathrm{CV}}+\rho_C,\quad
\widehat\rho_{\mathrm{CV}}+\rho_S,\quad
\widehat\rho_{\mathrm{CV}}+\rho_C+\rho_S.
\]
Here $\rho_C=\epsilon\sqrt{2K}=\sqrt2\epsilon$ uses the true contamination level.
For each $\test$, following \ref{shift:geom}, we independently generate four pairs of train and test samples, each containing $m=2000$ observations from each law. In batch $b$, we compute the unbiased squared-MMD estimate \citep[][Lemma 6]{gretton2012kernel}
\[
\widehat D_b=
\frac{\sum_{i\ne j}k(X^{\text{train}}_i,X^{\text{train}}_j)+\sum_{i\ne j}k(X^{\text{test}}_i,X^{\text{test}}_j)}{m(m-1)}
-\frac{2}{m^2}\sum_{i,j}k(X^{\text{train}}_i,X^{\text{test}}_j),
\]
where $X^{\text{train}}_i$ and $X^{\text{test}}_i$ denote independent train and test samples in that batch. We use
\[
\widehat\rho_S=\sqrt{\max\left\{0,\frac14\sum_{b=1}^4\widehat D_b\right\}},
\]
giving approximately $0.090934$ for the aligned target and $0.048613$ for the amplified target defined in Appendix \ref{app:sec:misaligned}. This estimate is fixed across replications.

\subsubsection{Solving MMD-DRO for this problem}
Following the batch discretisation approach of \cite{zhu2021kernel} (equation 7) and letting $\tilde{x}_{1:n}$ denote the observed data, the MMD-DRO problem in (\ref{eq:mmd-dro-dual}) can be approximated by:
\begin{align*}
    \min_{z\in\mathcal Z,\ g_0\in\mathbb R,\ g\in\mathcal H_k}
&\quad g_0+\frac1n\sum_{i=1}^n g(\widetilde x_i)+\rho\|g\|_{k}\\
\text{subject to}
&\quad (y_j-\xi_j^\top z)^2\leq g_0+g(\xi_j,y_j)
\quad\text{for} \quad s_j := (\xi_j,y_j) \in S, \quad j=1,\dots,M
\end{align*}
where $S = \{s_1:=(\xi_1,y_1),\dots,s_M:=(\xi_M,y_M)\}$ is a finite collection of constraint points consisting of the $n$ observed data $\tilde{x}_{1:n}$ and 2,000 additional points. To generate each additional point $s_j=(\xi_j,y_j)$, we draw the five coordinates of $\xi_j$ independently from $\operatorname{U}[-1,1]$ and draw $y_j$ independently from $\operatorname{U}[-3,3]$. The additional points are therefore sampled uniformly from the product domain $\mathcal X=[-1,1]^5\times[-3,3]$, independently of the training, contamination, and test distributions. These points do not certify the entire continuous-domain constraint but follow the implementation by \cite{zhu2021kernel}.

To solve the relaxed problem, we use the robust representer result of  \cite{zhu2021kernel}(Lemma B.1) which allows us to write $g$ as a weighted sum of kernel functions evaluated at the points in $S$:
\[
g(\cdot)=\sum_{j=1}^M\beta_jk(s_j,\cdot),
\qquad
\|g\|_{k}^2=\beta^\top\mathbf K\beta,
\]
where $\beta_j$ are optimisation coefficients and $\mathbf K_{j\ell}=k(s_j,s_\ell)$. 
To avoid unstable coefficients when $\mathbf K$ is nearly singular, we work in its eigenspace. Write $\mathbf K=U\Lambda U^\top$ using its positive eigenvalues and set $\Phi=U\Lambda^{1/2}$. With $\beta=U\Lambda^{-1/2}w$, the vector of evaluations is $g(S)=\Phi w$ and the RKHS norm is $\|w\|_2$. We therefore solve
\[
\begin{aligned}
\min_{z,g_0,w}
&\quad g_0+\frac1n\sum_{i=1}^n(\Phi w)_i+\rho\|w\|_2\\
\text{subject to}
&\quad (y_j-\xi_j^\top z)^2\leq g_0+(\Phi w)_j,
\quad j=1,\ldots,M,\\
&\quad \|z\|_2\leq3.
\end{aligned}
\]
The first $n$ rows correspond to the fitting observations. The objective is convex, each loss constraint places a convex quadratic below an affine function, and the decision constraint is a Euclidean ball. The problem therefore has a second-order cone representation.
In the implementation, we retain eigenvalues satisfying $\lambda>10^{-10}\max\{\lambda_{\max}(\mathbf K),1\}$ introducing an additional numerical approximation. We solve the conic program through CVXPY \citep{diamond2016cvxpy, agrawal2018rewriting} using \cite{mosek}, retrying failed solves with CLARABEL \citep{goulart2026clarabel}. At $\rho=0$, we directly solve least squares subject to $\|z\|_2\leq3$.

\subsubsection{Sensitivity to contamination and shift geometry}
\label{app:sec:misaligned}
In this section we examine whether the same conclusion holds when the contamination or test-shift geometry is changed. 
We retain $n=100$, $d=5$, $\train$, squared loss, decision constraint, product Matérn kernel, finite-support approximation as in Section \ref{sec:expB} of the main text. 

We consider three alternative settings. First, we retain the same \ref{shift:geom} (MMD) shifted test distribution as in the main-text experiment but replace \ref{cont:huber} by \ref{cont:adv} contamination. Under \ref{cont:adv}, exactly $\lfloor\epsilon n\rfloor$ observations are replaced by a maximiser of the squared loss at $\hat{z}^\star$, the test-risk minimiser estimated from an independent sample of $10^5$ test observations. Because these replacements are more severe,
we use $\epsilon \in \{0,0.01,0.02,0.05\}$. The test sample and test-risk minimiser are shared exactly with the corresponding \ref{cont:huber} experiment, so the comparison isolates the contamination mechanism. Second, we consider a misaligned \ref{shift:geom} (MMD) shift. The covariates are again translated by $0.1$ along the first dimension, but responses are generated using coefficient $1.2  z_0$ rather than $0.4 z_0$. Thus, unlike the aligned construction, the test-optimal coefficient is further away from zero.
Finally, we consider an asymmetric \ref{shift:density-band} shift. We draw $\xi \sim \operatorname{U}([-0.8,0.8]^5)$ and set $y=\xi^\top z_0 + \eta$. When $\xi^\top \mathbf{1}/\sqrt{5} > 0$, we draw $\eta$ from $N(0,0.4^2)$ with probability $1-a$, or from $-1+(0.4/\sqrt{3})T$, where $T\sim t_3$, with probability $a$. On the complementary half-space, $\eta \sim N(0,0.4^2)$. For $\test$ (as for $\train$), we retain the pair only if $|y|\leq 2.5$. This joint restriction means that the retained covariate marginal need not equal the clean training marginal.
We prescribe $\rho_S=0.05$ and calibrate the raw mixture amplitude $a$ using numerical approximation on the normalised joint densities, yielding $a \approx 0.0596$.

\begin{figure}
    \centering
    \includegraphics[width=\linewidth]{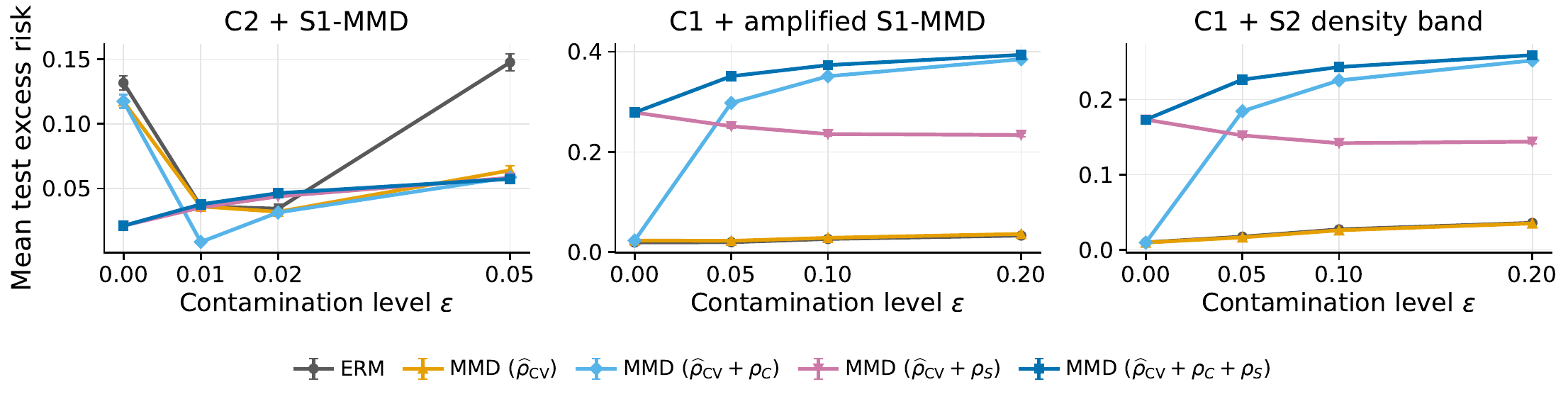}
    \caption{\textit{Sensitivity to contamination and shift geometry.}
    Left: \ref{cont:adv} contamination with the same \ref{shift:geom} (MMD) test distribution used in the Section \ref{sec:expB} experiment. Centre: \ref{cont:huber} contamination with an
  amplified \ref{shift:geom} (MMD) shift, for which the test regression coefficient is $1.2z_0$. Right: \ref{cont:huber} contamination with an asymmetric \ref{shift:density-band}
    density-band shift. Points report mean test excess risk over 30
    independent training replications; error bars show $\pm1$ standard error of the mean, conditional on the fixed calibration, test, and
    test-risk-oracle samples.}
    \label{fig:misaligned}
\end{figure}

Figure \ref{fig:misaligned} shows that under \ref{cont:adv} contamination, MMD-DRO remains beneficial at the largest contamination level ($\epsilon=0.05$): the mean excess risk is approximately $0.057$ for the fully inflated radius, compared with $0.147$ for ERM. At $\epsilon=0.01$ however, adding only $\rho_C$ performs best, while the fully inflated radius is already conservative.  Hence, even with the same test distribution, the preferred radius depends on the contamination geometry and severity. 
The contrast is stronger for the misaligned train-test shifts. Under both the amplified \ref{shift:geom} (MMD) shift and the misaligned \ref{shift:density-band} shift, ERM and MMD-DRO using only $\widehat{\rho}_{\text{CV}}$ have mean excess risks substantially smaller than MMD-DRO with an inflated radius as radius inflation moves the fitted coefficient towards zero even though the test-risk minimiser is not shifted in that direction. 

These observations do not contradict the excess-risk guarantees of Section \ref{sec:theory}. Radius inflation is designed to make the ambiguity set large enough to contain the test distribution under the stated assumptions and it does not encode the
direction of the distribution shift, nor does the guarantee imply that the largest valid radius must outperform ERM or a smaller-radius estimator on every test distribution and contamination setting. The examples therefore illustrate a genuine cost
of direction-agnostic robustness inherent to DRO with ball-shaped ambiguity sets: the proposed inflation can be highly effective when the worst-case direction induced by the ambiguity set is aligned with the test shift, but unnecessarily conservative when it is not.
In fact, in this case, these regressions use CV for the sampling part, numerical estimates of the shift contribution, and a finite-constraint approximation as described in the previous section. Consequently, the theorem's finite-sample coverage guarantee is not guaranteed for the fitted estimators shown here. Nevertheless, the trade-off between simultaneous robustness and conservativeness is still illustrated through this example.

\subsubsection{Additional details on the comparison with OR-WDRO} \label{app:sec:orwdro}
We provide the details of the comparison with OR-WDRO \citep{nietert2023outlier} in Section \ref{sec:expB}. For the methods to be comparable we consider the \ref{shift:geom}-$W_1$ setting wherein both methods are given the contamination fraction $\epsilon$ and a $W_1$-shift budget $\rho_0$. 
We use the regression setting of Section \ref{sec:expB} with squared loss, $n=100$, $d=5$ and $\cZ = \{z \in \bR^5: \|z\|_2 \leq 3\}$. The clean train distribution is as in Appendix \ref{app:sec:expB}: $\xi \sim \mathrm{U}([-0.8,0.8]^5)$ and $y = \xi^\top z_0 + \eta$ with $\eta \sim N(0,0.4^2)$ and $\|z_0\|_2 = 1.2$, retaining the pair only if $|y| \leq 2.5$.

\paragraph{Distribution Shift} The test distribution is the push-forward of the clean train distribution under $(\xi,y) \mapsto (\xi,cy)$, so that the test-optimal coefficient is $cz_0$. Table \ref{tab:orwdro} uses $c = 0.7$. The $W_1$ budget is known exactly: $W_1(\train,\test) = (1-c)\bE_{\train}|y|$, since the coupling that moves only $y$ gives the upper bound and the $1$-Lipschitz test function $(\xi,y)\mapsto|y|$ gives the matching lower bound. Numerical integration under the known train model gives $\bE_{\train}|y| \approx 0.549$, so that $\rho_0 \approx 0.165$ at $c=0.7$.

\paragraph{Contamination} We set $\epsilon = 0.1$. Under \ref{cont:huber}, each training observation is independently replaced with probability $\epsilon$ by an outlier with $\xi_C \sim \mathrm{U}([0.9,1]^5)$ and $y_C = \xi_C^\top z_0 - 1 + \eta$, as in Appendix \ref{app:sec:expB}. Under \ref{cont:adv}, exactly $\lfloor \epsilon n \rfloor$ observations are replaced by the point of $\cX = [-1,1]^5 \times [-3,3]$ that maximises the loss at $z_0$, namely $\xi = \operatorname{sign}(z_0)$ and $y = -3$, which also maximises the loss at $cz_0$. Both constructions fall within the contamination model of OR-WDRO, i.e. an $\epsilon$-fraction of arbitrary (TV) contamination of a distribution within $W_1$ distance $\rho_0$ of the test distribution.

\paragraph{MMD-DRO} We use the radius $\widehat\rho_{\mathrm{CV}} + \epsilon\sqrt{2} + \rho_S$, where $\epsilon\sqrt{2} = \epsilon\sqrt{2K}$ follows from Proposition \ref{prop:huber-adv} and $\rho_S = \rho_0\sqrt{\lambda_{\max}(-\nabla^2 k_0(0))}$ follows from Proposition \ref{prop:geom}. For the product Matérn-$3/2$ kernel of Appendix \ref{app:sec:expB}, $-\nabla^2 k_0(0)$ is diagonal with entries $3/\ell_\xi^2 = 12/5$ for the covariates and $3/\ell_y^2 = 4/3$ for the response, so $\rho_S = \sqrt{12/5}\,\rho_0 \approx 0.255$. The problem is solved using the finite-constraint approximation of Appendix \ref{app:sec:expB}, with the training observations and 2,000 additional constraint points.

\paragraph{OR-WDRO} We use the tractable reformulation of \citet[Theorem 2]{nietert2023outlier} with $p=1$ and second-moment ($\mathcal{G}_2$) side information, with contamination fraction $\epsilon$ and radius $\widehat\rho_{\mathrm{CV}} + \rho_0$. The squared loss is replaced by the maximum of 15 tangent lines. The centre of the side information is a coordinate-wise trimmed mean, as in \citet[Proposition 5]{nietert2023outlier}, and $\sigma^2$ is a trimmed second moment. Both are estimated from the contaminated training data. Since \cite{nietert2023outlier} specify $\sigma$ only up to constants, we use this data-driven choice of $\sigma^2$ so that the information given to both methods is the same.

\paragraph{Cross-validation and evaluation} For both methods, $\widehat\rho_{\mathrm{CV}}$ is selected by source-only 3-fold CV, scored with the $5\%$-trimmed validation loss as in Appendix \ref{app:sec:cv}, over a grid in $[0,0.3]$.  Excess risk is the test risk minus the risk of the test-optimal coefficient, where the test risk is estimated on 5,000 test samples and the optimum is fitted on $10^5$ test samples. Results are averaged over 30 replications.

\end{document}